\documentclass[11pt, twocolumn, switch]{article} 

\usepackage{preprint}
\usepackage{algorithm}
\usepackage{algorithmic}
\usepackage{amsmath, amsthm, amssymb, amsfonts}

\newcommand{\code}[1]{\texttt{#1}}
\usepackage{multirow}
\usepackage{array}
\usepackage{listings}
\usepackage[table]{xcolor}

\usepackage[numbers,square]{natbib}
\usepackage[utf8]{inputenc}	
\usepackage[T1]{fontenc}	
\usepackage{xcolor}		
\usepackage[colorlinks = true,
            linkcolor = purple,
            urlcolor  = blue,
            citecolor = cyan,
            anchorcolor = black]{hyperref}	
\usepackage{booktabs} 		
\usepackage{nicefrac}		
\usepackage{microtype}		
\usepackage{lineno}		
\usepackage{float}			

\usepackage{lipsum}		

\usepackage{newfloat}
\DeclareFloatingEnvironment[name={Supplementary Figure}]{suppfigure}
\usepackage{sidecap}
\sidecaptionvpos{figure}{c}

\usepackage{titlesec}
\titlespacing\section{0pt}{12pt plus 3pt minus 3pt}{1pt plus 1pt minus 1pt}
\titlespacing\subsection{0pt}{10pt plus 3pt minus 3pt}{1pt plus 1pt minus 1pt}
\titlespacing\subsubsection{0pt}{8pt plus 3pt minus 3pt}{1pt plus 1pt minus 1pt}

\title{CoEMA: A Self-Evolving Online Data Agent for Continuous Model Adaptation}

\usepackage{eso-pic}
\usepackage{tikz}
\usepackage{xcolor}
\PassOptionsToPackage{colorlinks=true,linkcolor=gray,urlcolor=gray}{hyperref}

\usepackage{footmisc}

\newcommand{\Author}[2]{
  \textbf{#1}\textsuperscript{#2}%
}

\author{
  \Author{Fangfei Liu}{1} \And
  \Author{Fan Liu}{2} \And
  \Author{Jindong Han}{3}
}

\date{%
  \textsuperscript{1}Beijing Institute of Technology\\
  \textsuperscript{2}The Hong Kong University of Science and Technology (Guangzhou)\\
  \textsuperscript{3}Shandong University
}

\begin{document}

\twocolumn[ 
  \begin{@twocolumnfalse} 

\maketitle
\thispagestyle{empty}

\begin{abstract}
Data agents have shown promise in automating model development, yet maintaining model effectiveness under evolving data distributions requires continuous monitoring and adaptive model updates. Extending data agents to online adaptation is challenging due to delayed and sparse feedback that obscures the contribution of individual updates, and limited drift environments that hinder the learning of transferable adaptation strategies. To address these challenges, we propose CoEMA, an online data agent that jointly evolves adaptation skills and learning environments through a bidirectional loop. Specifically, CoEMA employs counterfactual attribution and replay-based validation to extract reliable learning signals from delayed feedback, while combining realism-calibrated and feedback-driven environment generation to expand limited real-world drift scenarios and expose unresolved adaptation challenges. Experiments show that CoEMA achieves the best average accuracy and learns transferable adaptation skills that generalize beyond the drift patterns encountered during training.
\end{abstract}
\vspace{0.35cm}

  \end{@twocolumnfalse} 
] 



\section{Introduction}
\label{submission}

\begin{figure}[t]
    \centering
    \includegraphics[width=\columnwidth]{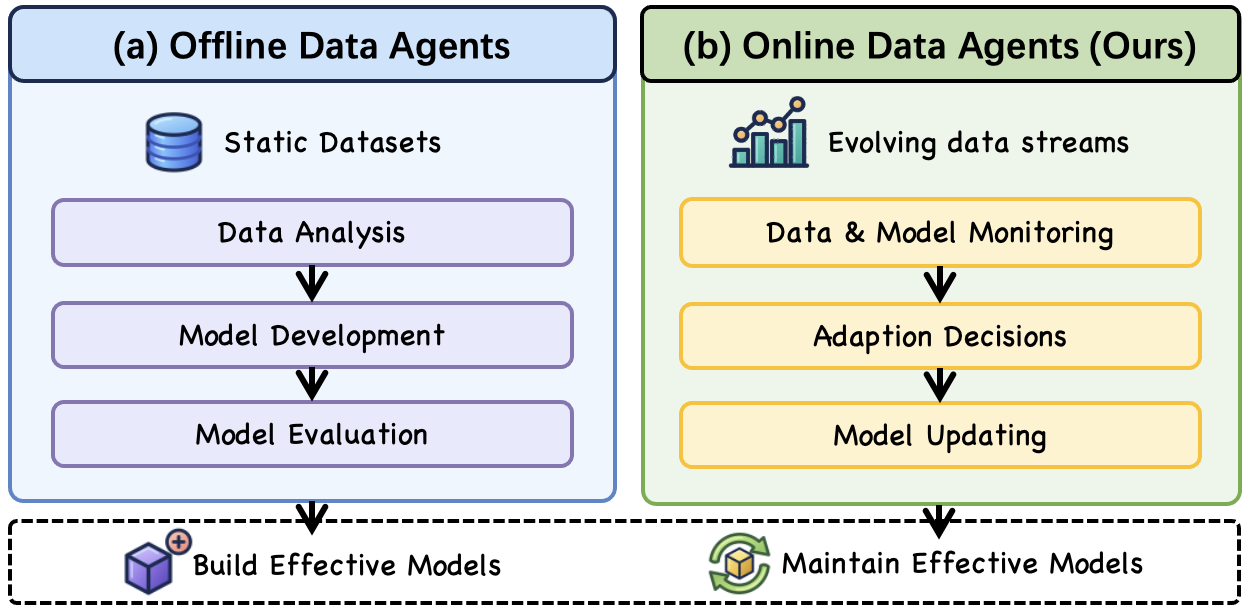}
    \caption{\textbf{Comparison of offline and online data agents.} (a) Offline data agents focus on building effective models from static datasets. (b) Online data agents (ours) focus on maintaining model effectiveness under evolving data streams by continuously monitoring and adaptively updating models.}
    \label{fig:motivation}
\end{figure}

Data agents have demonstrated considerable potential in automating data science workflows, particularly in developing effective models from static datasets. However, building an effective model offline does not guarantee its continued effectiveness after deployment, as data distributions may evolve over time~\citep{gama2014survey}. This motivates a shift from offline data agents that build effective models to online data agents that maintain model effectiveness under evolving data streams by continuously monitoring data and model performance and autonomously deciding when and how to update models (Figure~\ref{fig:motivation}).

Despite growing interest in data agents, their application to online model adaptation remains largely unexplored. To name a few, recent studies have leveraged LLM agents to automate data analysis, feature engineering, model selection, and pipeline construction~\citep{hong2025data,jiang2025aide,yang2025rdagent}, primarily within offline settings. Meanwhile, conventional online adaptation methods typically rely on predefined detection and update rules, limiting their flexibility across diverse drift scenarios. LLM agents offer a promising alternative through flexible reasoning and decision-making~\citep{xi2023survey,wang2023survey}, while their ability to learn from experience~\citep{shinn2023reflexion,zhao2024expel} opens new opportunities for developing transferable adaptation strategies.

However, extending data agents from offline to online settings is nontrivial due to two fundamental challenges. First, delayed and sparse feedback makes credit assignment difficult. The effectiveness of an adaptation strategy often emerges only over subsequent stream segments, making it difficult to attribute performance changes to individual actions (e.g., whether an accuracy improvement results from retraining the model, adjusting hyperparameters, or selecting more recent training samples)~\citep{lu2026epievolve}. Second, limited drift environments hinder the learning of transferable adaptation strategies. Real-world drift benchmarks are scarce, while fixed synthetic generators capture only a limited range of real-world drift characteristics (e.g., agents trained primarily on abrupt drift may struggle with gradual or recurring drift)~\citep{gama2014survey,lu2018learning,gama2013evaluation}.

To address these challenges, we propose the Environment--Skill Co-Evolving Model Adaptation Agent (CoEMA), an online data agent that improves its adaptation strategies by identifying what works from past experience and actively creating new experiences to overcome its current limitations. Specifically, CoEMA organizes this self-evolution process into two nested loops. The inner loop performs online model adaptation within given drift
environments: the agent uses existing skills and prediction feedback to decide when and how to update the predictive model. The outer loop improves adaptation by learning from execution trajectories, evolving skills, and generating new environments. Skill evolution uses counterfactual attribution and replay-based validation to extract reliable evidence from delayed and sparse feedback, while environment evolution combines RCDS for realistic drift scenarios with feedback-driven generation targeting current skill weaknesses. The evolved environments provide new experiences for skill refinement, and the resulting skills and observed failures guide subsequent environment evolution, forming a mutually reinforcing process that yields effective and transferable adaptation strategies.

Our contributions are summarized as follows:
\begin{itemize}
\item \textbf{Online Data Agent Task.} We extend data agents from offline model development to online model adaptation, formulating a new task in which agents continuously monitor model performance and autonomously decide when and how to update deployed models under evolving data streams.
\item \textbf{Environment--Skill Co-evolution.} We propose CoEMA, a self-evolving online data agent that jointly improves adaptation skills and learning environments. Its inner loop refines skills through counterfactual attribution and replay-based validation, while its outer loop generates diverse and realistic drift environments and targets weaknesses revealed by skill failures.
\item \textbf{Extensive Experiments.} We establish a benchmark spanning synthetic and real-world drift environments, systematically evaluate the effectiveness and transferability of CoEMA, and analyze its evolution dynamics. Results demonstrate that CoEMA outperforms competing baselines across both synthetic and real-world environments.
\end{itemize}
\section{Preliminaries}
\label{sec:preliminaries}

\textbf{Streaming Adaptation Task.}
A streaming adaptation task \(u=(\mathcal{D}_{\mathrm{train}},
\mathcal{D}_{\mathrm{stream}})\) consists of an initial labeled 
dataset \(\mathcal{D}_{\mathrm{train}}=\{(x_i^0,y_i^0)\}_{i=1}^{n_0}\) 
and a data stream \(\mathcal{D}_{\mathrm{stream}}=((x_t,y_t))_{t=1}^{T}\), 
where \((x_t,y_t)\sim P_t(X,Y)\). Given a predictive model 
\(f_\phi\) initially trained on \(\mathcal{D}_{\mathrm{train}}\), 
the goal is to maintain its predictive performance as 
\(P_t(X,Y)\) evolves over time $t$. Under the causal online setting, 
future samples are inaccessible, and each label \(y_t\) is 
revealed only after predicting \(x_t\).

\textbf{Online Data Agent.}
An LLM agent monitors the stream and decides when and how to update \(f_\phi\). It draws on a pool \(\mathcal{S}\) of reusable adaptation skills to maintain predictive performance.

\textit{Observation.}
At step \(j\), the agent receives an observation \(o_j\) summarizing the available stream information and feedback on past predictions (Appendix~\ref{app:stream_observation}). The decision history \(h_j=(o_0,\tau_0,a_0,\ldots,o_{j-1},\tau_{j-1},a_{j-1},o_j)\) records the thought \(\tau_i\) and action \(a_i\) at step~\(i\).

\textit{Decision-making.}
Following ReAct~\citep{yao2023react}, the agent generates a thought and an action, \((\tau_j,a_j)\sim\pi_\theta(\cdot\mid h_j,\mathcal{S})\), where \(\theta\) denotes the LLM parameters. The action \(a_j\in\mathcal{A}\) takes one of three forms (Appendix~\ref{app:action_space}). \(\text{Predict}(N)\) applies the current model to the next \(N\) samples. \(\text{Retrain}(\mathcal{I},N)\) retrains \(f_\phi\) on labeled samples from the historical interval \(\mathcal{I}=[t_{\mathrm{start}},t_{\mathrm{end}}]\) before predicting the next \(N\) outcomes. Finally, \(\text{AdoptSkill}(s)\) invokes the selected skill \(s\in\mathcal{S}\).

\textit{Environment interaction.}
After executing \(a_j\), the environment evaluates earlier predictions using only samples whose labels have been revealed. It includes this feedback in the next observation \(o_{j+1}\). The process stops when the stream ends or the agent has made \(\mathcal{T}\) decisions.

\textbf{Optimization Objective.}
Effective online model adaptation requires reusable strategies for deciding when and how to update models under diverse drift conditions. Rather than implicitly encoding these strategies in LLM parameters, we represent them as explicit adaptation skills that can be individually evaluated and refined, facilitating continual improvement from limited and delayed feedback. With the LLM parameters \(\theta\) fixed, we therefore optimize the skill pool \(\mathcal{S}\) to minimize the expected per-sample prediction loss across streaming adaptation tasks:
\begin{equation}
\begin{split}
\mathcal{S}^{*} \in {}&
\operatorname*{arg\,min}_{\mathcal{S}\in\mathbb{S}_{\mathrm{causal}}}
\mathop{\mathbb{E}}\limits_{\substack{u\sim p(u)\\ \xi\sim\mu_{\mathcal{S}}(\cdot\mid u)}} \\
&\quad \left[\frac{1}{T}\sum_{t=1}^{T}\ell(\hat{y}_t,y_t)\right],
\end{split}
\label{eq:stream_objective}
\end{equation}
where \(\ell\) is the task-specific prediction loss, \(p(u)\) denotes the task distribution, \(\xi\) is an interaction trajectory induced by the skill-conditioned policy \(\mu_{\mathcal{S}}\), and \(\mathbb{S}_{\mathrm{causal}}\) denotes the set of feasible skill pools satisfying the causal constraints.

\section{Methodology}
\label{sec:methods}

\begin{figure*}[t]
  \centering
  \includegraphics[width=\textwidth]{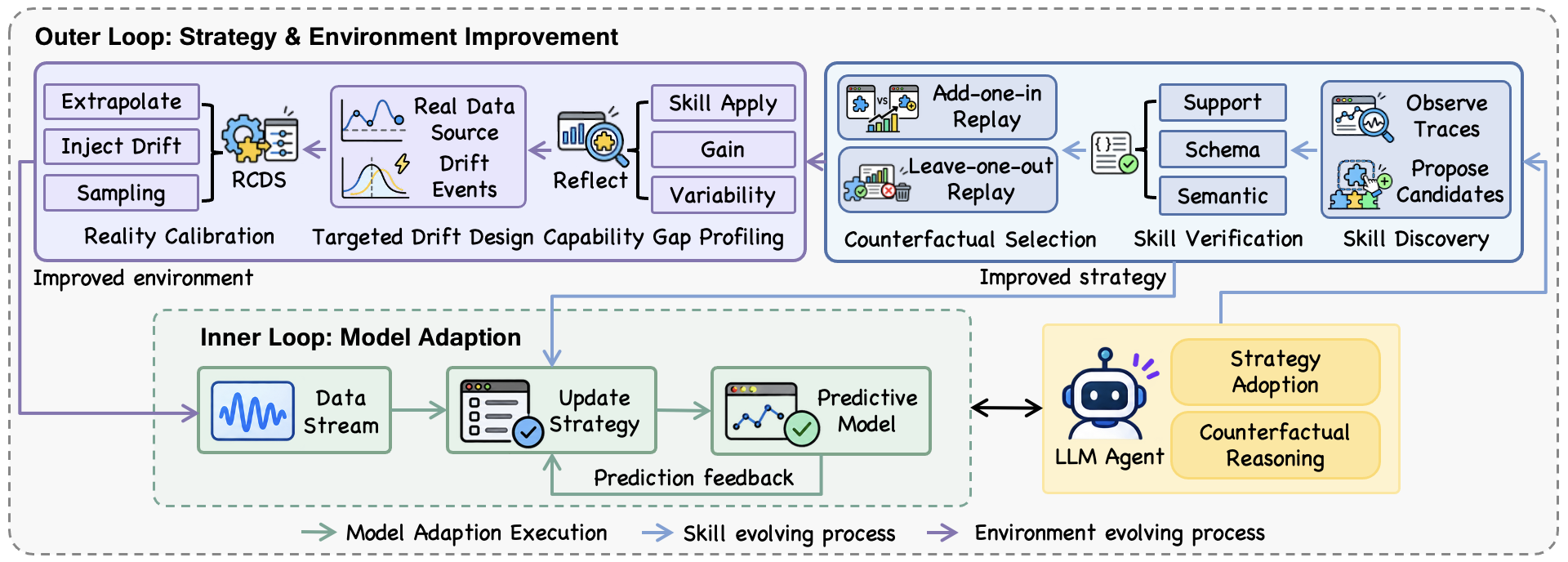}
  \caption{The overall structure of CoEMA.}
  \label{fig:framework}
\end{figure*}

In this section, we present CoEMA, an online data agent that 
maintains model effectiveness under evolving data streams 
while continuously improving its adaptation strategies. 
As illustrated in Figure~\ref{fig:framework}, CoEMA operates 
through two nested loops. The inner loop performs online 
model adaptation, where the agent leverages existing skills 
and prediction feedback to dynamically decide when and how 
to update the predictive model. The outer loop improves the agent's adaptation capabilities by learning from execution trajectories and generating new learning environments.

\subsection{Skill-Environment Co-Evolution}

To solve the optimization problem in Eq.~\ref{eq:stream_objective},
CoEMA iteratively improves the skill pool $\mathcal{S}$ through
interactions with evolving environments. Let $\mathcal{S}_r$ denote the skill
pool at evolution round $r$, and
$\mathcal{E}_r=(\mathcal{E}^{\mathrm{in}}_r,
\mathcal{E}^{\mathrm{out}}_r)$ denote the corresponding hold-in
and hold-out environments. Each round consists of three steps.

\textbf{Agent Execution.}
The online data agent equipped with $\mathcal{S}_r$ interacts
with the hold-in environments to collect execution trajectories:
\begin{equation}
\mathcal{T}^{\mathrm{in}}_r =
\operatorname{Rollout}(\mu_{\mathcal{S}_r},
\mathcal{E}^{\mathrm{in}}_r).
\label{eq:agent_execution}
\end{equation}
These trajectories capture the agent's adaptation decisions
and their associated prediction feedback.

\textbf{Counterfactual Skill Distillation.}
Given the collected trajectories, CoEMA identifies candidate
skills and evaluates their contributions in the hold-out
environments:
\begin{equation}
\begin{aligned}
(\mathcal{S}_{r+1},\mathcal{F}_r)
= {}& \operatorname{SkillEvolve}
\bigl(\mathcal{S}_r, \mathcal{T}^{\mathrm{in}}_r, \mathcal{E}^{\mathrm{out}}_r \bigr),
\end{aligned}
\label{eq:skill_evolution}
\end{equation}
where $\mathcal{F}_r$ denotes the evaluation feedback revealing
the effectiveness and limitations of adaptation skills. The skill pool is refined through counterfactual attribution and replay based comparative tests on $\mathcal{E}^{\mathrm{out}}_r$
(Section~\ref{sec:skill_lifecycle}).

\textbf{Skill-Guided Drift Synthesis.}
CoEMA uses the evaluation feedback $\mathcal{F}_r$ to generate new drift environments targeting unresolved adaptation challenges (Section~\ref{sec:environment_lifecycle}):
\begin{equation}
\begin{aligned}
\mathcal{E}_{r+1} = {}&
\operatorname{EnvEvolve}\bigl(\mathcal{E}_r, \mathcal{F}_r \bigr),
\end{aligned}
\label{eq:environment_evolution}
\end{equation}

The updated skill pool $\mathcal{S}_{r+1}$ and environments
$\mathcal{E}_{r+1}$ are used in the next evolution round,
allowing the agent to progressively improve its adaptation
strategies through reliable skill evaluation and targeted
environment exploration.

\subsection{Counterfactual Skill Distillation}
\label{sec:skill_lifecycle}

In this step, reusable knowledge is distilled from the held-in traces
\(\mathcal{T}^{\mathrm{in}}_r\) and validated on the hold-out environments
\(\mathcal{E}^{\mathrm{out}}_r\), as formulated in
Eq.~\ref{eq:skill_evolution}. This process consists of three components, namely
skill discovery, skill verification, and counterfactual selection, which are described below.

\textbf{Skill Discovery.} The online data agent runs with \(\mathcal{S}_r\) on the hold-in environments and record interaction trajectories as
\(\mathcal{T}^{\mathrm{in}}_r\). A proposal agent then identifies recurring data observations and consistently effective action patterns, and translates the former into trigger conditions and the latter into action forms, formalizing each candidate as a reusable \code{Skill}:
\[
\mathcal{C}_r = \operatorname{SkillProposeAgent}(\mathcal{S}_r, \mathcal{T}^{\mathrm{in}}_r),
\]
where each \(c\in\mathcal{C}_r\) denotes a candidate skill. The concrete form of a Skill is detailed in Appendix~\ref{app:skill_definition}.

\textbf{Skill Verification.}
A verification agent assesses each candidate skill \(c\in\mathcal{C}_r\) on the hold-in traces along three dimensions, namely structural validity, semantic validity, and empirical support. Structural validity requires schema satisfaction, well-formed triggers, and executable actions. Semantic validity requires coherent trigger conditions and consistent actions. Empirical support requires sufficient occurrences of the trigger conditions and supporting execution outcomes
in $\mathcal{T}^{\mathrm{in}}_r$. Only candidates passing all checks enter the verified set:
\[
\mathcal{C}^{\prime}_r
= \operatorname{SkillVerifyAgent}(\mathcal{C}_r, \mathcal{T}^{\mathrm{in}}_r).
\]

\textbf{Counterfactual Selection.}
Following skill verification, we conduct a two-stage comparative testing process on
the hold-out environments \(\mathcal{E}^{\mathrm{out}}_r\) to first admit
beneficial skills from \(\mathcal{C}^{\prime}_r\) and then retire outdated
ones from the working pool. Let \(\mu_{\mathcal{S}}\) denote the agent
operating with skill pool \(\mathcal{S}\), and let
\(\operatorname{Acc}(\mu_{\mathcal{S}}, E_i)\) denote its accuracy on
environment \(E_i \in \mathcal{E}^{\mathrm{out}}_r\).

In the admission stage, we measure the gain of each verified candidate
\(c\in\mathcal{C}^{\prime}_r\) by comparing the augmented pool
\(\mathcal{S}_r\cup\{c\}\) against \(\mathcal{S}_r\) on each hold-out
environment \(E_i\):
\begin{equation}
\begin{aligned}
\Delta_i^{\mathrm{add}}(c) &= \operatorname{Acc}\left(\mu_{\mathcal{S}_r \cup \{c\}}, E_i\right) \\
&\quad - \operatorname{Acc}\left(\mu_{\mathcal{S}_r}, E_i\right).
\end{aligned}
\label{eq:add_gain}
\end{equation}
Let \(\bar{\Delta}^{\mathrm{add}}(c)\) denote the average gain across all environments. To ensure robust improvement and prevent overfitting to
specific environments, a candidate \(c\) is admitted only if it strictly satisfies:
\begin{equation}
\begin{aligned}
&\bar{\Delta}^{\mathrm{add}}(c) > 0, \\
&\max_i \Delta_i^{\mathrm{add}}(c) > \tau, \\
&\min_i \Delta_i^{\mathrm{add}}(c) \ge -\tau,
\end{aligned}
\label{eq:add_condition}
\end{equation}
where \(\tau > 0\) is a tolerance threshold. Admitted candidates are ranked by their average gain and added to the pool subject to a predefined capacity limit, yielding an intermediate working pool \(\mathcal{S}^{\prime}_r\).

In the retirement stage, we estimate whether each skill
\(s\in\mathcal{S}^{\prime}_r\) is harmful. For each decision \(j\), let
\(N_j\) be the batch size, \(p_j\) the observed batch accuracy when \(s\)
was used, and \(\widetilde p_j\) the counterfactual batch accuracy if \(s\)
had not been used. Let \(\mathcal{J}_s\) be the set of decisions that used \(s\). We define the local counterfactual benefit of \(s\) as the weighted average accuracy change:
\begin{equation}
g(s) = \frac{\sum_{j\in\mathcal{J}_s}N_j(p_j-\widetilde p_j)}
{\sum_{j\in\mathcal{J}_s}N_j}.
\label{eq:skill_review}
\end{equation}
A skill that is used sufficiently often but has \(g(s)<0\) is flagged as potentially harmful and enters formal review.

For a flagged skill \(s\) in the current working pool \(\mathcal{S}^{\prime}_r\), we evaluate its removal gain by comparing the pool without \(s\) against the current pool:
\begin{equation}
\begin{aligned}
\Delta_i^{\mathrm{rm}}(s) &= \operatorname{Acc}\left(\mu_{\mathcal{S}^{\prime}_r \setminus \{s\}}, E_i\right) \\
&\quad - \operatorname{Acc}\left(\mu_{\mathcal{S}^{\prime}_r}, E_i\right).
\end{aligned}
\label{eq:remove_gain}
\end{equation}
Let \(\bar{\Delta}^{\mathrm{rm}}(s)\) be the average removal gain. A skill \(s\) is permanently retired if and only if removing it does not harm overall performance, satisfying
\begin{equation}
\begin{aligned}
& \bar{\Delta}^{\mathrm{rm}}(s) \ge 0, \\
& \max_i \Delta_i^{\mathrm{rm}}(s) > \tau,\\
& \min_i \Delta_i^{\mathrm{rm}}(s) \ge -\tau.
\end{aligned}
\label{eq:remove_condition}
\end{equation}
After each accepted removal, the working pool and evaluation records are updated, and the next flagged skill is reviewed, keeping at least one skill. For each retained skill in \(\mathcal{S}_{r+1}\), the feedback \(\mathcal{F}_r\) in Eq.~\ref{eq:skill_evolution} include the execution record and counterfactual selection performance:
\begin{equation}
\begin{aligned}
\mathcal{F}_r
&=
\Bigl(
\mathcal{T}^{\mathrm{out}}_r,\;
\{\Delta_i^{\mathrm{add}}(c)\}_{c\in\mathcal{S}_{r+1},\,i\in\mathcal{E}^{\mathrm{out}}_r},\\
&\qquad
\{\Delta_i^{\mathrm{rm}}(c)\}_{c\in\mathcal{S}_{r+1},\,i\in\mathcal{E}^{\mathrm{out}}_r}
\Bigr).
\end{aligned}
\label{eq:feedback_def}
\end{equation}

\subsection{Skill-Guided Drift Synthesis}
\label{sec:environment_lifecycle}

Following Eq.~\ref{eq:environment_evolution}, this step adopts the evaluation feedback \(\mathcal{F}_r\) to generate new environments that target unresolved adaptation challenges. The evolution proceeds through capability gap profiling, targeted drift design, and reality calibration. 

\textbf{Capability Gap Profiling.} From \(\mathcal{E}_r\), we retain only the environments that remain unsolved yet discriminative. Let
\(A_i=\max_c \mathrm{acc}_i^c\),
\(\Gamma_i=\max_c\Delta_i(c)\), and \(V_i=\operatorname{Var}_c(\Delta_i(c))\).
We retain \(E_i\) only if it is still unsolved, its gain remains insufficient, and skills are discriminative on it, i.e.,
\begin{equation}
1-\max(\mathrm{acc}_i^0,A_i)>\delta,\quad
\Gamma_i<\eta,\quad
V_i>\nu,
\label{eq:retain_condition}
\end{equation}
where \(\delta\), \(\eta\), and \(\nu\) denote the threshold for accuracy, target gain, and variance  respectively. The retained environments are denoted by \(\mathcal{E}_{r+1}^{\mathrm{retain}}\).

\textbf{Targeted Drift Design.}
Based on the skill pool, evaluation feedback and
retained environments, the environment generation agent produces the environment parameter configurations.
\begin{equation}
\mathcal{P}_{r+1}
= \operatorname{EnvProposeAgent}
\bigl(\mathcal{P}_r, \mathcal{F}_r, \mathcal{E}_{r+1}^{\mathrm{retain}}\bigr),
\label{eq:environment_proposal}
\end{equation}
\(\mathcal{P}_{r+1}=\{\xi_{r+1,i}\}_{i=1}^{|\mathcal{E}_r|}\) denotes the configuration set of \(\mathcal{E}_{r+1}\), where \(\xi_{r,i}=(\mathcal{C}_{\mathrm{source}},K,\varepsilon)\)
instantiates \(E_i\in\mathcal{E}_r\). Here,
\(\mathcal{C}_{\mathrm{source}}\) is the source of real environments used for generation, \(K\) is the number of calibration blocks, and \(\varepsilon=(\kappa,k_\varepsilon,h_\varepsilon,\lambda_\varepsilon,\mathcal{V}_\varepsilon)\) is a drift event in which \(\kappa\) specifies the drift type,
\(k_\varepsilon\) is the onset block index, \(h_\varepsilon\) is the drift
horizon controlling how fast the transition completes, \(\lambda_\varepsilon\) is the drift magnitude, and \(\mathcal{V}_\varepsilon\) is the set of features affected by the drift.

\textbf{Reality Calibration.}
To alleviate the scarcity of real-world drift data, Real-Data-Calibrated Environment Generation (RCDS) injects controllable drift paths into statistically realistic streams. Given a configuration \(\xi_{r+1,i}\), RCDS partitions \(\mathcal{C}_{\mathrm{source}}\) into \(K\) calibration blocks and summarizes each block \(k\) by a joint statistical state
\(\Phi_k=(M_k,C_k,\boldsymbol{\rho}_k,H_k)\). Here, \(M_k\) records feature means and standard deviations, \(C_k\) captures feature correlations,
\(\boldsymbol{\rho}_k\) is the empirical class proportion, and \(H_k\) stores the standardized deviation of each class-conditional feature mean from the block-level mean. Starting from this calibration sequence, RCDS extrapolates base states by extending the differences between adjacent real-source blocks. It then injects drift events \(\varepsilon\) to perturb the states. For each event, the state after the event onset is updated by interpolating from the current state toward the event-specific
target state:
\begin{equation}
\begin{aligned}
\Phi_l^{(\varepsilon)}
&= \operatorname{Stab}\!\left(
(1-\alpha_{\varepsilon,l})\Phi_l^{(\varepsilon-1)}
+\alpha_{\varepsilon,l}\Phi_\varepsilon^\star
\right), \\
\alpha_{\varepsilon,l}
&= \min\!\left(1,\frac{l-k_\varepsilon}{h_\varepsilon}\right),
\quad l>k_\varepsilon,
\end{aligned}
\label{eq:drift_path}
\end{equation}
where \(h_\varepsilon\) controls how fast the transition completes and \(\lambda_\varepsilon\) controls the drift magnitude. Finally, RCDS samples features from a class-conditional Gaussian whose mean is shifted by \(H_l(z,:)\odot\boldsymbol{\sigma}_l\) and whose covariance is built from the standardized correlation matrix with a small stabilization
term. This procedure yields each instantiated environment \(E_{r+1,i}=\operatorname{RCDS}(\xi_{r+1,i})\) in \(\mathcal{E}_{r+1}\).

\section{Experiments}

\subsection{Setup}

\textbf{Benchmark.} To evaluate the effectiveness of CoEMA, we follow the standard evaluation setting in online adaptation, conducting experiments 
on 10 synthetic environments (Appendix~\ref{app:synthetic_environments}) 
and 10 real-world environments (Appendix~\ref{app:real_environments}). All evaluation environments are kept separate from the hold-in and 
hold-out environments used during self-evolution to prevent data leakage. 
Each environment is formulated as a streaming adaptation task 
\(u = (\mathcal{D}_{\mathrm{train}}, \mathcal{D}_{\mathrm{stream}})\), 
as defined in Section~\ref{sec:preliminaries}, with prediction accuracy 
averaged over the entire data stream as the primary evaluation metric. 
For further analysis, we use the widely adopted MOA framework 
\cite{bifet2010moa} to generate environments with controlled drift patterns.

\noindent \textbf{Baselines.} 
We compare CoEMA with representative baselines across three categories: 
(1) \emph{Traditional online adaptation methods}, including Random Forest (RF) \cite{breiman2001random} with ADWIN or DDM \citep{bifet2007adwin,gama2004ddm}, Hoeffding Adaptive Tree (HAT) \citep{bifet2009hat}, and Online Bagging (OB) \citep{oza2001online}, which adapt through drift detection or 
incremental model updates.
(2) \emph{Data science agents}, including R\&D-Agent \citep{yang2025rdagent} and AIDE \citep{jiang2025aide}, which automate data science workflows. 
(3) \emph{Self-evolving agents}, including A-MEM \citep{xu2025amem} and GEPA \citep{agrawal2026gepa}, which improve agent performance through dynamic memory management and reflective prompt optimization, respectively.


\noindent \textbf{Implementation Details.} We adopt \texttt{DeepSeek-Flash} \citep{deepseekai2026deepseekv4}, \texttt{MiMo-V2.6-Flash} \citep{mimo2026v26flash}, \texttt{Step-5} \citep{stepfun2026step5}, and \texttt{GPT-6-Luna} \citep{openai2026gpt6luna} as the backbone models for all LLM-based methods. Main results are reported across all four backbones; unless otherwise stated, all ablation and analysis experiments use \texttt{DeepSeek-Flash} as the default backbone. For the base predictor, CoEMA and all compared LLM Agents are initialized with the same RF configuration to ensure a fair comparison. All models follow the same online evaluation protocol, where each sample is predicted before its ground-truth label is revealed. CoEMA undergoes 10 rounds of self-evolution with 20 environments per round, starting from an empty skill pool. During online adaptation, we impose a time budget of 10800 seconds per environment and constrain the prediction horizon to \(n \in [50, 500]\) samples.

\subsection{Main Results}

\begin{figure}[t]
    \centering
    \includegraphics[width=\columnwidth]{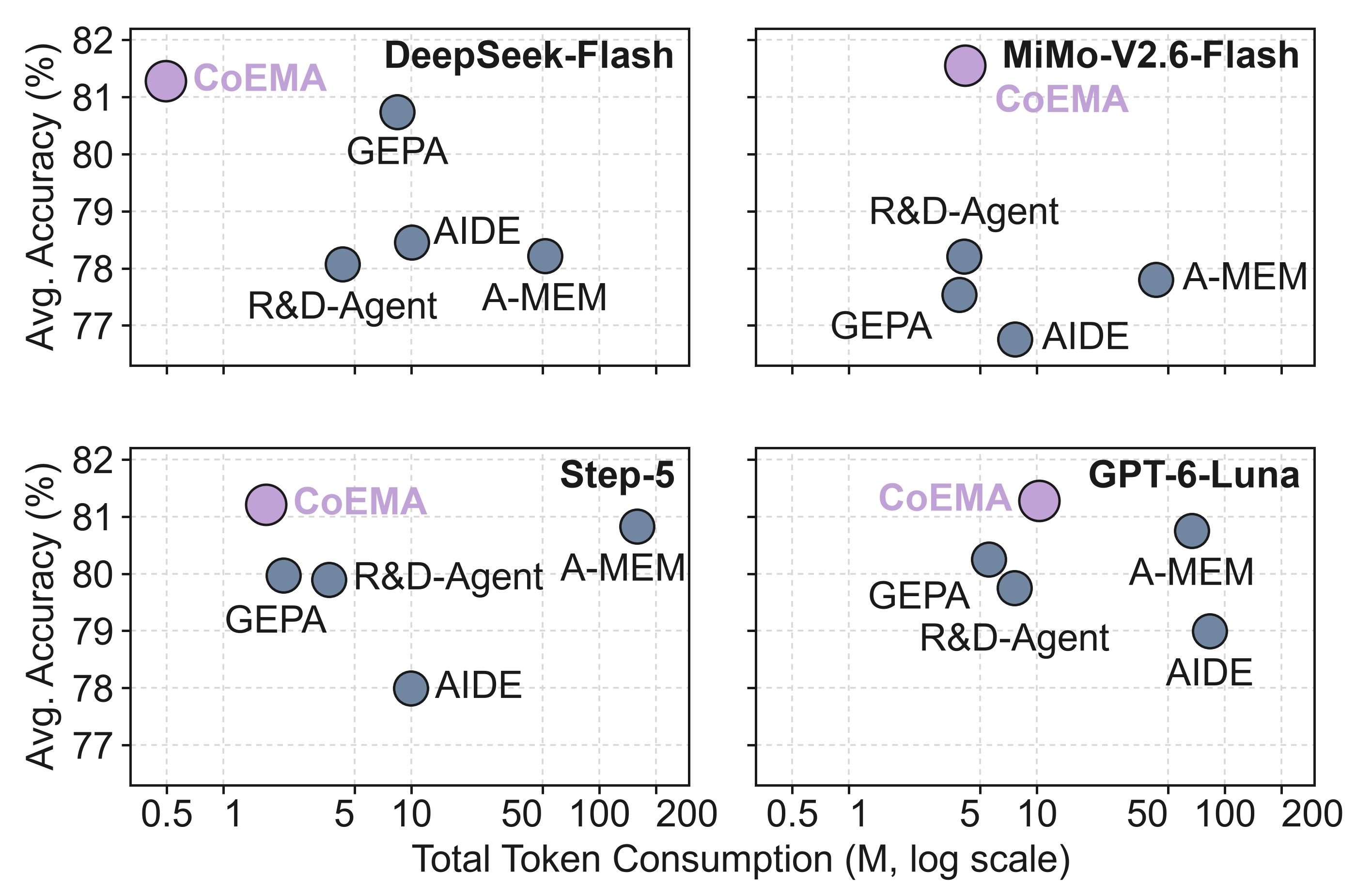}
    \caption{Accuracy versus total token consumption on different backbones. Both metrics are averaged over all synthetic and real environments.}
    \label{fig:accuracy_vs_token}
\end{figure}

Table~\ref{tab:accuracy-comparison} reports per-environment accuracy, while Fig.~\ref{fig:accuracy_vs_token} illustrates the accuracy-cost trade-off across backbones. We highlight three key findings.

\noindent (1) \emph{CoEMA consistently outperforms existing
online adaptation methods and LLM agents.} CoEMA achieves the highest overall average accuracy on the combined synthetic and real-world benchmarks across all four backbones, outperforming the strongest traditional baselines by 5.58--5.92 percentage points. Compared with the strongest LLM-based baselines, CoEMA achieves gains of 0.38--3.35 percentage points, demonstrating the effectiveness of learning adaptive update strategies through environment-skill co-evolution.

\noindent (2) \emph{CoEMA generalizes across backbones
and unseen environments.} Across the four backbones, CoEMA ranks among the top two methods in 15--19 out of 20 environments, including 18 and 19 out of 20 environments with DeepSeek-Flash and MiMo-V2.6-Flash, respectively. Notably, despite evolving skills in synthetic environments, CoEMA maintains consistent advantages on unseen real-world streams, suggesting that the co-evolution process facilitates learning transferable adaptation strategies beyond specific drift patterns.

\noindent (3) \emph{CoEMA achieves a favorable
accuracy-cost trade-off.} With DeepSeek-Flash, CoEMA reduces token
consumption by 88.5\%--99.0\% compared with LLM-based baselines while
achieving higher accuracy. With MiMo-V2.6-Flash, CoEMA maintains the highest accuracy at a token cost comparable to the most efficient baselines. CoEMA also achieves the highest overall accuracy on Step-5 and GPT-6-Luna while consuming relatively fewer tokens, indicating that the advantage is consistent across backbones. These results highlight the benefits of reusing evolved skills rather than repeatedly reasoning over similar adaptation scenarios.

\begin{table*}[htbp]
      \centering
      \caption{Full-stream accuracy performance comparison across methods. The best available result within each environment is shown in \textbf{bold}, and the second best is \underline{underlined}.}
      \label{tab:accuracy-comparison}

      \definecolor{groupheader}{RGB}{226,224,235}
      \definecolor{headergray}{RGB}{235,235,235}
      \definecolor{rowgray}{RGB}{247,247,247}

      \scriptsize
      \setlength{\tabcolsep}{2pt}
      \renewcommand{\arraystretch}{0.95}
      \renewcommand{\multirowsetup}{\centering}

      \resizebox{\textwidth}{!}{
      \begin{tabular}{>{\centering\arraybackslash}m{2.8cm} l *{20}{c}}
      \toprule
      \multirow{2}{*}{\textbf{Category}}
      & \multirow{2}{*}{\textbf{Method}}
      & \multicolumn{10}{c}{\cellcolor{groupheader}\textbf{Synthetic Test Sets}}
      & \multicolumn{10}{c}{\cellcolor{groupheader}\textbf{Real Test Sets}} \\
      \cmidrule(lr){3-12}\cmidrule(lr){13-22}
      & & eval1 & eval2 & eval3 & eval4 & eval5 & eval6 & eval7 & eval8 & eval9 & eval10
      & airl. & conn. & cove. & covp. & elec. & gest. & ozon. & phis. & spam & weat. \\
      \cmidrule(lr){1-2}\cmidrule(lr){3-12}\cmidrule(lr){13-22}
      \multirow{4}{*}{Traditional}
      & RF+ADWIN
      & 0.712 & 0.717 & 0.804 & 0.519 & 0.658 & 0.446 & 0.610 & 0.644 & 0.665 & 0.751
      & 0.623 & 0.676 & 0.776 & 0.762 & 0.738 & 0.354 & 0.939 & 0.934 & 0.891 & 0.776 \\
      & RF+DDM
      & 0.712 & 0.636 & 0.804 & 0.519 & 0.794 & 0.583 & 0.610 & 0.663 & 0.665 & 0.751
      & 0.623 & 0.708 & 0.761 & 0.745 & 0.762 & 0.323 & 0.940 & 0.924 & 0.253 & 0.705 \\
      & HAT
      & 0.826 & 0.859 & 0.798 & \underline{0.619} & 0.746 & 0.808 & 0.728 & 0.622 & 0.847 & 0.763
      & 0.604 & 0.688 & 0.781 & 0.836 & 0.773 & 0.368 & 0.940 & 0.909 & 0.871 & 0.741 \\
      & OB
      & 0.828 & 0.855 & 0.787 & \textbf{0.628} & 0.719 & 0.808 & 0.730 & 0.638 & 0.843 & 0.785
      & 0.599 & 0.693 & 0.827 & 0.822 & 0.774 & 0.371 & 0.940 & 0.908 & 0.751 & 0.753 \\
      \midrule
      \rowcolor{headergray}
      \multicolumn{22}{c}{\textbf{DeepSeek-Flash}} \\
      \midrule
      \multirow{2}{*}{Offline Data Agent}
      & R\&D-Agent
      & 0.833 & 0.717 & 0.936 & 0.593 & 0.807 & 0.802 & 0.610 & \underline{0.732} & 0.884 & \textbf{0.812}
      & 0.618 & 0.716 & 0.891 & \textbf{0.914} & 0.762 & 0.416 & 0.940 & 0.950 & 0.935 & 0.747 \\
      & AIDE
      & 0.810 & \underline{0.866} & 0.914 & 0.565 & 0.828 & 0.802 & 0.797 & 0.721 & 0.875 & 0.784
      & 0.617 & 0.720 & 0.896 & 0.858 & 0.737 & 0.400 & 0.940 & 0.947 & 0.835 & \textbf{0.779} \\
      \cmidrule(lr){2-22}
      \multirow{3}{*}{Self-envolving Agent}
      & A-MEM
      & 0.809 & 0.832 & 0.914 & 0.571 & 0.823 & 0.769 & 0.786 & 0.721 & 0.815 & 0.797
      & 0.604 & 0.720 & \textbf{0.920} & 0.874 & 0.767 & \underline{0.419} & 0.940 & 0.949 & 0.835 &
      \underline{0.778} \\
      & GEPA
      & \underline{0.840} & 0.861 & \underline{0.942} & 0.603 & \underline{0.841} & \textbf{0.823} &
      \underline{0.863} & 0.730 & \underline{0.887} & \underline{0.805}
      & 0.595 & \textbf{0.742} & 0.910 & 0.908 & \underline{0.777} & 0.416 & 0.937 & \underline{0.951} &
      \underline{0.946} & 0.768 \\
      & \textbf{CoEMA(Ours)}
      & \textbf{0.842} & \textbf{0.870} & \textbf{0.951} & 0.598 & \textbf{0.844} & \underline{0.818} &
      \textbf{0.865} & \textbf{0.740} & \textbf{0.892} & \underline{0.805}
      & \textbf{0.624} & \underline{0.741} & \underline{0.913} & \underline{0.913} & \textbf{0.784} & \textbf{0.421} &
      \textbf{0.943} &
      \textbf{0.954} & \textbf{0.963} & 0.775 \\
      \midrule
      \rowcolor{headergray}
      \multicolumn{22}{c}{\textbf{MiMo-V2.6-Flash}} \\
      \midrule
      \multirow{2}{*}{Offline Data Agent}
      & R\&D-Agent
      & \underline{0.838} & 0.850 & \underline{0.947} & 0.573 & \underline{0.835} & 0.613 & 0.786 & \underline{0.732}
      & 0.874 & \textbf{0.813}
      & 0.616 & 0.721 & \underline{0.909} & 0.878 & 0.753 & 0.385 & \textbf{0.944} & 0.944 & 0.874 & 0.756 \\
      & AIDE
      & 0.805 & 0.833 & 0.804 & 0.580 & 0.825 & 0.705 & 0.784 & 0.723 & 0.816 & 0.780
      & 0.608 & \underline{0.737} & \textbf{0.918} & \underline{0.900} & 0.754 & \underline{0.421} & 0.940 & 0.946 & 0.835
      & \textbf{0.785} \\
      \cmidrule(lr){2-22}
      \multirow{3}{*}{Self-envolving Agent}
      & A-MEM
      & 0.828 & 0.839 & 0.917 & 0.576 & 0.770 & 0.693 & \underline{0.853} & 0.702 & 0.818 & 0.787
      & 0.595 & 0.716 & 0.859 & 0.874 & \underline{0.764} & 0.405 & 0.940 & 0.946 & \underline{0.925} & 0.756 \\
      & GEPA
      & 0.820 & \underline{0.859} & 0.938 & 0.576 & \underline{0.835} & 0.741 & 0.782 & 0.723
      & \underline{0.886} & 0.796
      & 0.594 & 0.707 & 0.880 & 0.887 & 0.748 & 0.397 & 0.941 & \underline{0.949} & 0.686 & 0.765 \\
      & \textbf{CoEMA(Ours)}
      & \textbf{0.851} & \textbf{0.882} & \textbf{0.954} & 0.596 & \textbf{0.846} & \textbf{0.829}
      & \textbf{0.877} & \textbf{0.750} & \textbf{0.889} & \underline{0.812}
      & \textbf{0.627} & \textbf{0.743} & \underline{0.909} & \textbf{0.908} & \textbf{0.787}
      & \textbf{0.441} & \underline{0.943} & \textbf{0.951} & \textbf{0.937} & \underline{0.779} \\
      \midrule
      \rowcolor{headergray}
      \multicolumn{22}{c}{\textbf{Step-5}} \\
      \midrule
      \multirow{2}{*}{Offline Data Agent}
      & R\&D-Agent & \underline{0.842} & 0.777 & 0.946 & 0.599 & 0.841 & 0.798 & \underline{0.870} & 0.688 & 0.885 & 0.796 & 0.614 & 0.727 & 0.893 & 0.894 & \underline{0.783} & 0.410 & \underline{0.938} & 0.946 & 0.963 & 0.769 \\
      & AIDE & 0.810 & 0.824 & 0.919 & 0.573 & 0.785 & 0.703 & 0.797 & 0.732 & 0.821 & 0.802 & \underline{0.616} & \underline{0.734} & \underline{0.903} & 0.885 & 0.755 & \underline{0.426} & \underline{0.938} & 0.953 & 0.835 & 0.788 \\
      \cmidrule(lr){2-22}
      \multirow{3}{*}{Self-evolving Agent}
      & A-MEM & 0.835 & \underline{0.870} & 0.942 & 0.610 & 0.835 & \textbf{0.824} & 0.863 & \underline{0.736} & \underline{0.890} & \textbf{0.831} & 0.592 & 0.735 & \textbf{0.907} & \textbf{0.911} & 0.781 & 0.371 & \textbf{0.940} & 0.952 & \textbf{0.971} & 0.770 \\
      & GEPA & 0.813 & 0.828 & \underline{0.955} & 0.595 & \textbf{0.848} & 0.814 & 0.848 & 0.724 & 0.880 & \underline{0.810} & 0.608 & 0.719 & 0.887 & 0.894 & 0.761 & 0.385 & 0.937 & 0.950 & \underline{0.967} & \underline{0.771} \\
      & \textbf{CoEMA(Ours)}
      & \textbf{0.845} & \textbf{0.873} & \textbf{0.957} & 0.587 & \underline{0.844} & \underline{0.820} & \textbf{0.873} & \textbf{0.741} & \textbf{0.898} & 0.806 & \textbf{0.620} & \textbf{0.738} & \textbf{0.907} & \underline{0.906} & \textbf{0.784} & \textbf{0.428} & \textbf{0.940} & 0.942 & 0.958 & \textbf{0.775} \\
      \midrule
      \rowcolor{headergray}
      \multicolumn{22}{c}{\textbf{GPT-6-Luna}} \\
      \midrule
      \multirow{2}{*}{Offline Data Agent}
      & R\&D-Agent & 0.834 & 0.858 & 0.941 & 0.575 & 0.833 & 0.795 & 0.855 & 0.738 & 0.892 & 0.791 & \underline{0.611} & 0.718 & \textbf{0.920} & 0.840 & 0.758 & 0.404 & \underline{0.941} & \underline{0.953} & 0.917 & \textbf{0.776} \\
      & AIDE & 0.823 & \underline{0.878} & 0.938 & 0.588 & 0.836 & 0.788 & 0.858 & 0.730 & 0.879 & 0.779 & 0.610 & 0.709 & 0.911 & 0.830 & 0.755 & 0.382 & 0.939 & 0.946 & 0.835 & 0.785 \\
      \cmidrule(lr){2-22}
      \multirow{3}{*}{Self-evolving Agent}
      & A-MEM & 0.838 & \textbf{0.879} & \underline{0.947} & 0.588 & \underline{0.838} & \textbf{0.821} & \textbf{0.871} & \textbf{0.750} & \textbf{0.893} & \textbf{0.814} & 0.606 & 0.711 & 0.897 & 0.899 & 0.767 & 0.395 & 0.939 & \textbf{0.955} & \textbf{0.971} & 0.772 \\
      & GEPA & 0.831 & 0.867 & 0.945 & 0.575 & 0.836 & 0.802 & 0.857 & 0.729 & 0.875 & \underline{0.804} & 0.606 & \underline{0.740} & 0.895 & 0.905 & 0.782 & \underline{0.424} & 0.935 & 0.950 & 0.917 & \underline{0.775} \\
      & \textbf{CoEMA} & \textbf{0.843} & 0.858 & \textbf{0.955} & 0.587 & \textbf{0.840} & \underline{0.818} & \underline{0.859} & \underline{0.742} & \underline{0.890} & 0.800 & \textbf{0.625} & \textbf{0.748} & \underline{0.919} & \textbf{0.918} & \textbf{0.785} & \textbf{0.439} & \textbf{0.943} & \underline{0.953} & \underline{0.960} & 0.773 \\
      \bottomrule
    \end{tabular}
    }
\end{table*}

\subsection{Ablation Study}
\begin{figure}[t]
  \centering
  \includegraphics[width=\columnwidth]{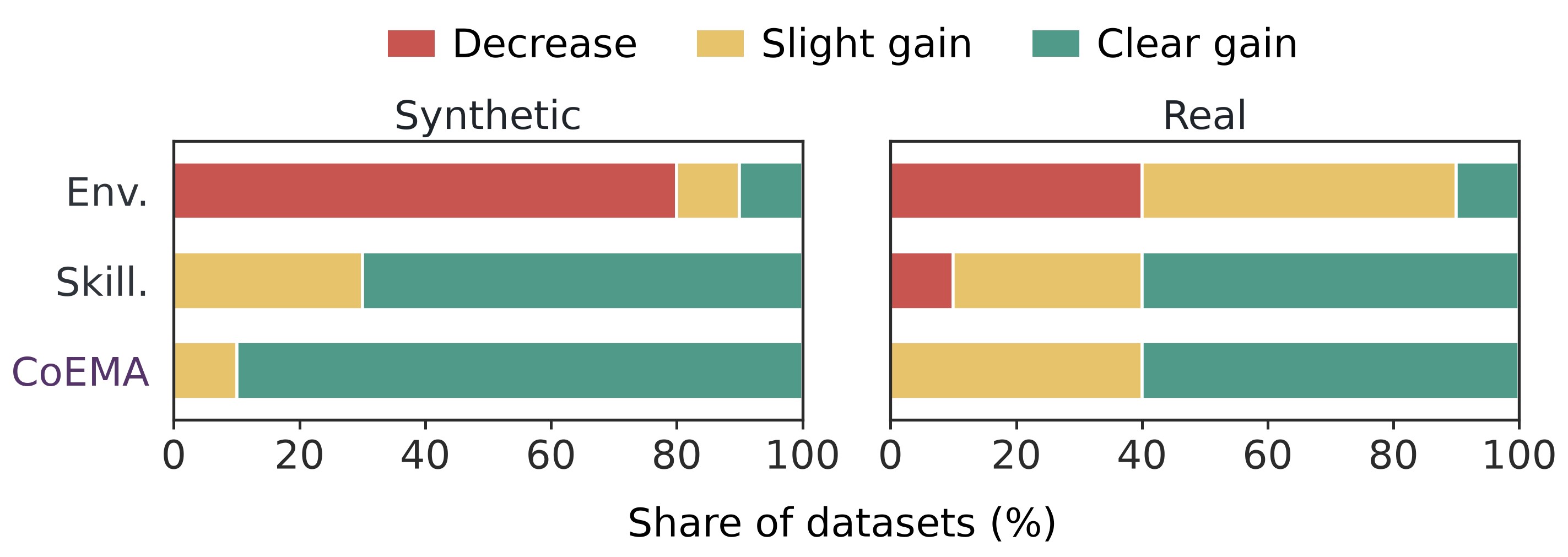} 
  \caption{Improvement of different ablation groups over the Base Agent. The performance changes are grouped by the gain relative to the Base Agent: \textcolor{red!70!black}{Decrease} (gain \(< 0\)), \textcolor{yellow!70!black}{Slight gain} (\(0 \leq \text{gain} < 1\%\)), and \textcolor{teal!70!black}{Clear gain} (\(\text{gain} \geq 1\%\)).}
  \label{fig:ablation_all}
\end{figure}

We compare CoEMA with three variants:  (1) \textsc{Base Agent}, without self-evolution; (2) \textsc{Env Lifecycle Only}, without skill evolution; and (3) \textsc{Skill Lifecycle Only}, which evolves skills 
on static MOA environments (Appendix~\ref{app:moa_environments_ablation}). Table~\ref{tab:ablation} and Fig.~\ref{fig:ablation_all} 
highlight three findings.
\noindent (1) \emph{Effectiveness of self-evolution.}
CoEMA improves over the Base Agent by 2.24 and 2.59 percentage 
points on synthetic and real-world environments, respectively, 
with clear gains in 75\% of environments and no degradation. \noindent (2) \emph{Importance of skill evolution.}
Environment evolution alone leads to performance degradation 
in 60\% of environments, suggesting that exposure to diverse 
environments is insufficient without consolidating experience 
into reusable skills. \noindent (3) \emph{Benefits of environment evolution.} Compared with evolving skills on static MOA environments, 
CoEMA further improves performance in 14 out of 20 environments, 
suggesting that dynamic environment evolution facilitates 
learning more transferable adaptation skills.

\begin{table}[htbp]
  \centering
  \caption{Ablation study of CoEMA. The best result is shown in \textbf{bold} and the second best is \underline{underlined}.}
  \label{tab:ablation}
  
  \definecolor{groupheader}{RGB}{226, 224, 235}
  
  \footnotesize
  \setlength{\tabcolsep}{2pt}
  \renewcommand{\arraystretch}{0.95}
  
  \definecolor{rowgray}{RGB}{247,247,247}
  \rowcolors{2}{rowgray}{white}
  
  \resizebox{\columnwidth}{!}{
  \begin{tabular}{@{} l cccc || l cccc @{}}
  \toprule
  \rowcolor{white}
  \multicolumn{5}{c}{\cellcolor{groupheader}\textbf{Synthetic Test Sets}} & \multicolumn{5}{c}{\cellcolor{groupheader}\textbf{Real Test Sets}} \\
  \cmidrule(lr){1-5} \cmidrule(lr){6-10}
  Data & Base & Env. & Skill. & CoEMA & Data & Base & Env. & Skill. & CoEMA \\
  \midrule
  eval1  & \underline{0.819} & 0.797 & 0.838 & \textbf{0.842} & airl. & \underline{0.624} & 0.623 & 0.619 & \textbf{0.624} \\
  eval2  & \underline{0.837} & 0.825 & \underline{0.861} & \textbf{0.870} & conn. & 0.730 & 0.737 & \textbf{0.747} & \underline{0.741} \\
  eval3  & 0.934 & 0.932 & \underline{0.940} & \textbf{0.951} & cove. & 0.881 & 0.879 & \underline{0.904} & \textbf{0.913} \\
  eval4  & 0.583 & \textbf{0.602} & 0.597 & \underline{0.598} & covp. & 0.866 & 0.839 & \underline{0.903} & \textbf{0.913} \\
  eval5  & 0.832 & \underline{0.841} & 0.840 & \textbf{0.844} & elec. & 0.783 & 0.767 & \textbf{0.785} & \underline{0.784} \\
  eval6  & 0.775 & 0.766 & \underline{0.816} & \textbf{0.818} & gest. & 0.387 & 0.387 & \textbf{0.427} & \underline{0.421} \\
  eval7  & 0.834 & 0.826 & \underline{0.861} & \textbf{0.865} & ozon. & 0.935 & \textbf{0.945} & \underline{0.942} & 0.942 \\
  eval8  & 0.712 & 0.699 & \underline{0.735} & \textbf{0.740} & phis. & 0.945 & 0.946 & \underline{0.948} & \textbf{0.954} \\
  eval9  & 0.878 & 0.871 & \textbf{0.893} & \underline{0.892} & spam  & 0.865 & 0.955 & \underline{0.959} & \textbf{0.963} \\
  eval10 & 0.797 & 0.793 & \textbf{0.806} & \underline{0.805} & weat. & 0.755 & 0.762 & \underline{0.771} & \textbf{0.775} \\
  \cmidrule(lr){1-5} \cmidrule(lr){6-10}
  \textbf{Avg.} & 0.800 & 0.795 & \underline{0.819} & \textbf{0.823} & \textbf{Avg.} & 0.777 & 0.784 & \underline{0.800} & \textbf{0.803} \\
  \bottomrule
  \end{tabular}
  }
\end{table}

\subsection{Further Analysis}
\begin{figure}[t]
    \centering
    \includegraphics[width=\columnwidth]{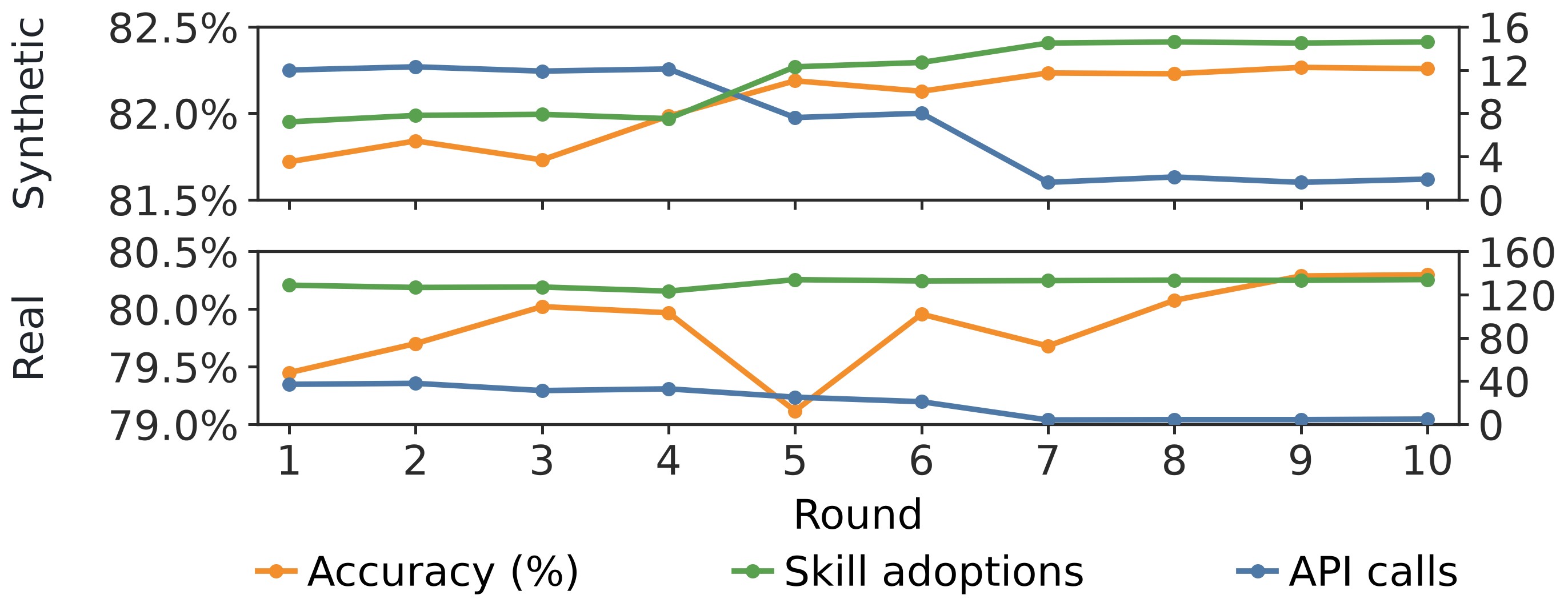}
    \caption{Evolution of the agent's capabilities over successive rounds (\(r_1\)-\(r_{10}\)).}
    \label{fig:round-evolution-combined}
\end{figure}

\noindent \textbf{(1) Evolution Analysis.}
Fig.~\ref{fig:round-evolution-combined} shows that, over ten  evolution rounds, CoEMA improves average accuracy by 2.26  and 2.60 percentage points on synthetic and real-world environments, respectively, while increasing skill adoption and reducing LLM API calls. Notably, these trends extend to unseen real-world environments, despite skills being 
exclusively evolved in synthetic environments. These results suggest 
that self-evolution progressively transforms interaction experience into transferable skills, enabling more accurate and efficient adaptation.

\begin{figure}[t]
    \centering
    \includegraphics[width=\columnwidth]{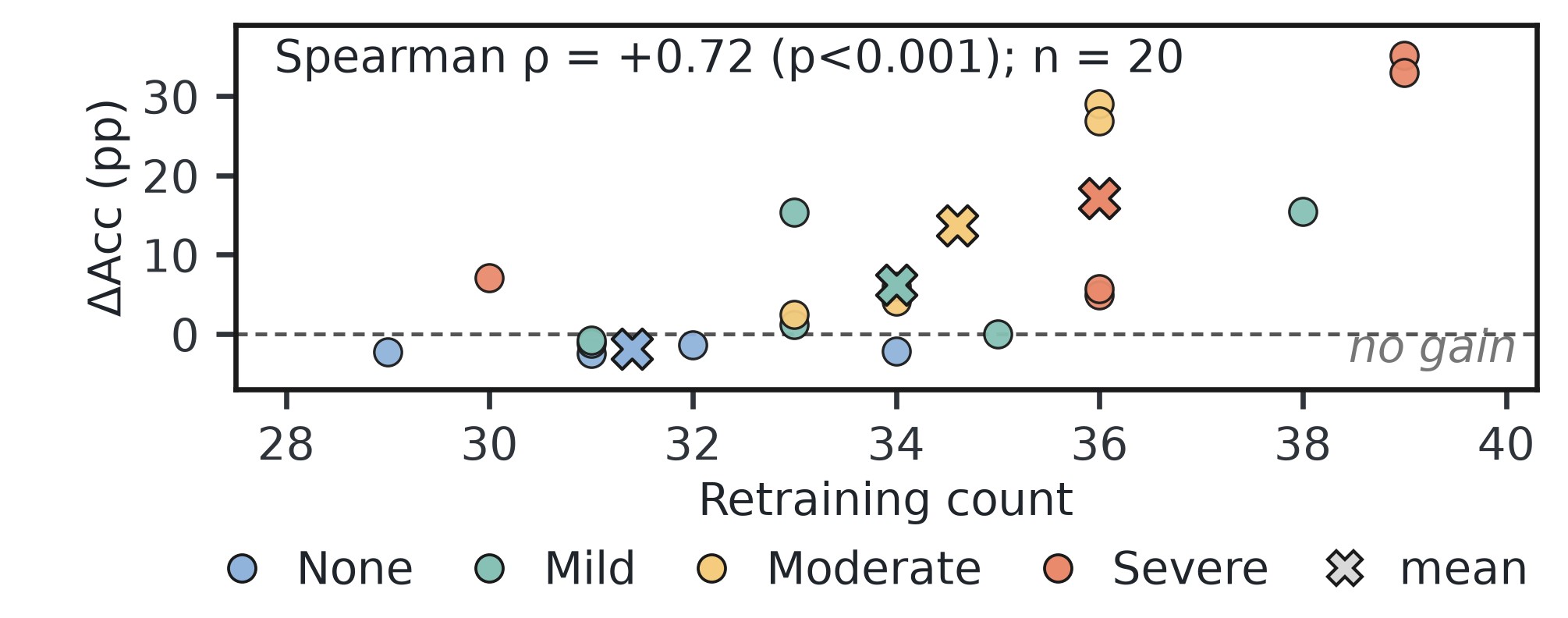}
    \caption{Gain over static RF versus retraining count.}
    \label{fig:gain_vs_retrain}
  \end{figure}

\begin{figure}[t]
    \centering
    \includegraphics[width=\columnwidth]{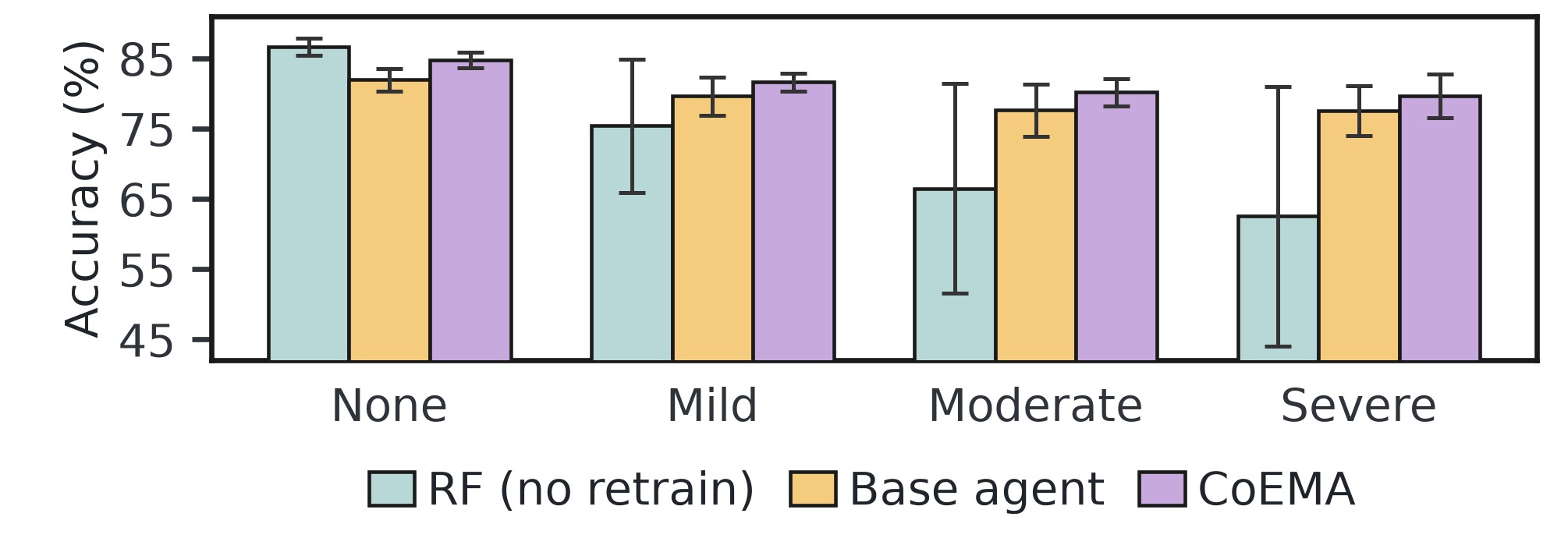}
    \caption{Average accuracy of increasing drift severity.}
    \label{fig:accuracy_by_level}
  \end{figure}

\noindent \textbf{(2) Robustness Analysis.}
We evaluate CoEMA on 20 MOA streams across four drift 
severity levels (Appendix~\ref{app:moa_environments_robustness}).
As shown in Figs.~\ref{fig:gain_vs_retrain} 
and~\ref{fig:accuracy_by_level}, retraining frequency is 
positively correlated with accuracy gains 
(Spearman $\rho=0.72$, $p<0.001$).
CoEMA achieves comparable accuracy to the Base Agent 
under no or mild drift, while maintaining approximately 
80\% accuracy under severe drift, where static RF 
substantially degrades. Moreover, CoEMA exhibits lower 
performance variability than the Base Agent under moderate 
and severe drift, demonstrating that evolved skills enable 
more robust adaptation to changing data distributions.

\begin{figure}[t]
    \centering
    \includegraphics[width=\columnwidth]{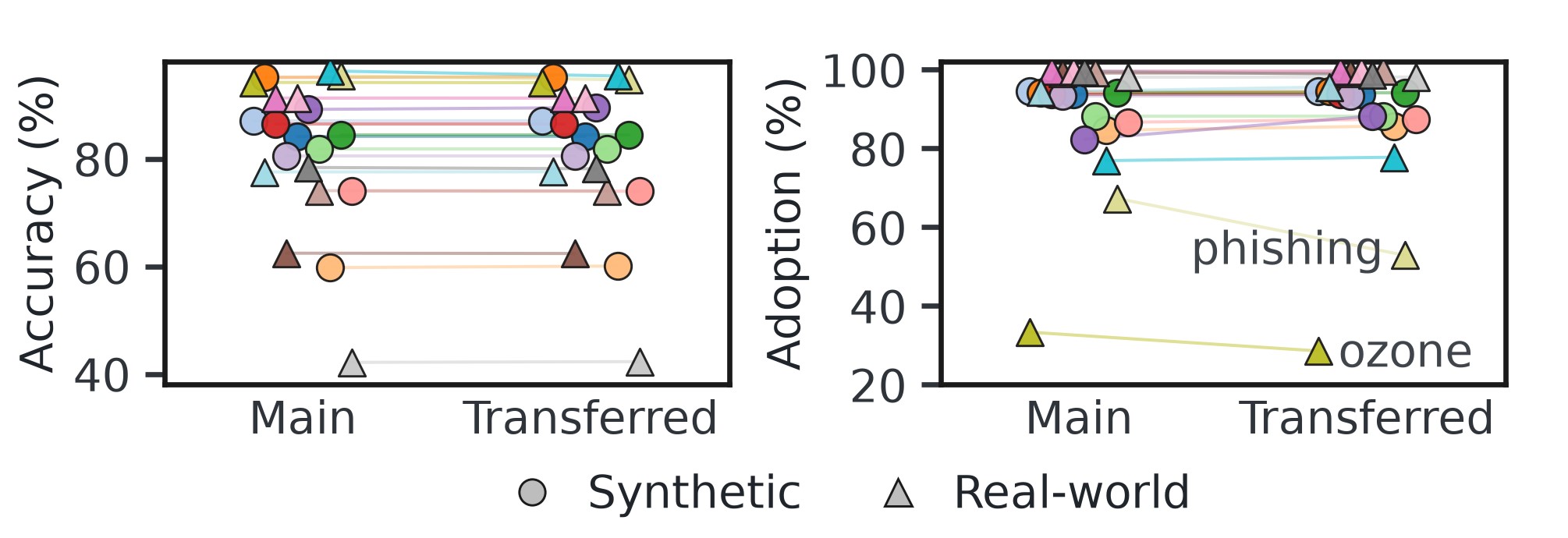}
    \caption{Cross-model transferability of the evolved skill set.}
    \label{fig:skill_transfer}
  \end{figure}

\noindent \textbf{(3) Transferability Analysis.}
Finally, we transfer the skills evolved by \texttt{DeepSeek-Flash} 
to \texttt{Step-5} without further evolution. As shown in Fig.~\ref{fig:skill_transfer}, the mean absolute difference in prediction accuracy is only 0.15 percentage points across 20 evaluation environments, with no individual difference exceeding 1 percentage point. Skill adoption is also largely retained, with a mean absolute difference of 1.53 percentage points. These results suggest that evolved skills encode reusable adaptation knowledge rather than backbone-specific behavior.

\section{Related Works}

\textbf{Online Model Adaptation.} 
Existing online model adaptation methods generally follow two paradigms: drift-triggered retraining and continuous online updating. The former employs detectors that monitor prediction errors~\citep{gama2004ddm,baena2006eddm} or statistical changes in data streams~\citep{bifet2007adwin,raab2020kswin} to identify drift and trigger model updates, while the latter incrementally adapts models through online gradient descent, sliding window learning, or dynamic ensembles~\citep{kolter2007dynamic,elwell2011learn}. Despite their effectiveness, they typically rely on predefined adaptation rules, limiting their flexibility in handling diverse and context-dependent drift patterns. While LLM agents have shown promise in automating offline data science workflows, their application to online model adaptation remains largely unexplored. In this work, CoEMA explores this direction by reasoning about evolving data and model performance to autonomously determine when and how to adapt models, while continually refining its adaptation skills through experience.

\textbf{LLM Agents for Data Science.} 
Existing LLM-based data agents primarily focus on automating offline data science workflows, including data analysis, feature engineering, model selection and optimization. Representative systems include Data Interpreter~\citep{hong2025data}, which decomposes complex tasks and iteratively verifies generated code, and AIDE~\citep{jiang2025aide} and R\&D-Agent~\citep{yang2025rdagent}, which automate model development through iterative experimentation. Although recent studies have explored LLM agents for time-series forecasting in streaming settings~\citep{feng2026kairosagent,tao2026memcast,lu2026epievolve}, maintaining model effectiveness under evolving data streams remains largely unexplored. Unlike offline data agents, online data agents need to continuously assess model performance and adapt their updating strategies despite delayed feedback and limited drift environments.

\textbf{Self-Evolving Agents.}
Self-evolving agents improve their capabilities by extracting and retaining reusable knowledge from past interactions. To name a few, Reflexion~\citep{shinn2023reflexion} converts feedback into verbal reflections, ExpeL~\citep{zhao2024expel} extracts knowledge from past trajectories, ReasoningBank~\citep{ouyang2026reasoningbank} distills strategies from successes and failures, ACE~\citep{zhang2026ace} updates a contextual playbook, and PRACTICE~\citep{bai2026practice} refines a skill library through structured edits. These methods primarily focus on how agents learn from experience, with less attention to how their learning environments can evolve. This limitation is particularly evident in online model adaptation, where the scarcity of explicit drift annotations and real-world drift environments hinders the acquisition of transferable adaptation skills. In contrast, CoEMA jointly evolves adaptation skills and learning environments, using skill failures to guide environment generation and new environments to drive further skill refinement.

\section{Conclusion}
In this work, we present CoEMA, a self-evolving agent framework 
for online model adaptation that jointly evolves environments 
and adaptation skills. By combining realism-calibrated environment 
generation with replay-based skill refinement, CoEMA progressively 
transforms interaction experience into reusable adaptation knowledge. 
Experiments across synthetic and real-world streams demonstrate 
its effectiveness, efficiency, and robustness, while cross-model 
transfer further highlights the generalizability of evolved skills. 
Future work will explore richer adaptation action spaces and 
self-evolution under more constrained feedback budgets.

\section*{Impact Statement}
This paper presents CoEMA, an online data agent for maintaining predictive model effectiveness under evolving data streams. It may reduce manual monitoring and update effort in streaming applications, but automated adaptation can also propagate data biases, errors, and privacy risks, especially under delayed or sparse feedback. High-stakes deployments should therefore include human oversight and careful validation. We do not identify additional novel societal risks beyond these general concerns.

\section*{AI Disclosure Statement}
During the preparation of this work, the authors used ChatGPT and DeepSeek to assist with implementing and debugging portions of the experimental code, and to support research ideation and the refinement of conceptual ideas. All AI-assisted outputs were reviewed, verified, and, where necessary, modified by the authors. The authors are fully responsible for the correctness, originality, and integrity of all code, analyses, and scientific claims reported in this paper.

\newpage
\appendix
\onecolumn
\section*{Appendix}
\counterwithin{table}{section}
\section{Online Adaptation Agent Protocol}
\label{app:protocol}

\subsection{Action Space}
\label{app:action_space}

When executing the online-updated agent, three action forms are accepted:
\begin{lstlisting}
{"skill_id": "none", "kind": "predict", "n": N,
 "start": null, "end": null, "reason": "..."}

{"skill_id": "none", "kind": "retrain", "n": N,
 "start": START, "end": END, "reason": "..."}

{"skill_id": "<matched advisory skill id>", "reason": "..."}
\end{lstlisting}

For free actions, $N\in[50,500]$ whenever at least 50 rows remain, and $N\in[1,\text{remaining}]$ otherwise. A retrain interval must satisfy $0\le \text{START} < \text{END} \le \text{seen}$, i.e.\ it may use only rows that have already been revealed, and the retrained model is fitted on exactly that interval. The new model is used for the $N$ rows of the current action and is carried forward until the next retrain. An adopted Skill carries no free parameters: its trigger is evaluated by the harness on the current context, and its stored action (including $N$ and, for retraining, the \code{last\_k} window) is applied verbatim.

\subsection{Stream Visibility Harness}
\label{app:trusted_harness}

Every stream is owned by a \emph{harness}. The adapter never receives a file handle, a dataframe, or a future slice of the stream. It interacts with the harness only through a request/response loop, and at any decision point it may
observe only the prefix that the harness has already revealed. This enforces causality structurally rather than by convention: no amount of prompting can expose a row that has not yet been delivered.

At the start of a run the harness supplies a single \emph{training
observation}: the training split, its labels, the class prior, and the summary statistics. It then repeatedly executes the following loop.

\begin{enumerate}
  \item \textbf{Context request.} The harness sends the adapter a context
  object containing only pre-decision information: the number of rows seen,
  the number of rows remaining, the number of rows since the last retrain, the
  statistics of the most recently revealed block, the drift/error signals
  computed from revealed rows, and a short history of previous decisions.
  \item \textbf{Skill resolution.} If any \code{required} Skill matches the
  context, the harness executes that Skill's action immediately and does
  \emph{not} query the language model. Required Skills are ordered by
  \code{priority} (larger first). The model is consulted only when no required
  Skill matches.
  \item \textbf{Decision.} The adapter returns exactly one JSON object. It may
  choose a free action or at most one currently matched \code{advisory}
  Skill.
  \item \textbf{Validation.} The harness rejects malformed JSON, unknown
  Skill identifiers, unmatched Skills, and out-of-range parameters, and
  retries the decision up to a fixed number of attempts. For an adopted
  Skill, the harness does not trust the returned parameters: it recomputes
  the Skill's exact action and rejects any mismatch.
  \item \textbf{Execution.} The harness consumes the next $n$ stream rows,
  obtains one prediction per row from the frozen classifier, and only then
  reveals the corresponding labels.
  \item \textbf{Scoring and feedback.} The harness scores the chosen action on
  the consumed block and also scores the \emph{opposite} action on the same
  rows. It then updates the context and returns to step~1.
\end{enumerate}

The adapter never emits per-row predictions. The classifier is a fixed Random Forest; the adapter's action space is \emph{when to predict} and \emph{when and on which revealed window to retrain}. Consequently, the only way the adapter can influence accuracy is by choosing prediction horizons and retrain points.

\section{Evaluation Environments}
\label{app:evaluation_environments}

CoEMA is evaluated on two complementary environment families. The
\emph{synthetic} family consists of Controlled Drift Streams (RCDS) generated from ten calibration datasets; each stream is materialised once, frozen, and reused verbatim by every method and every round. The \emph{real} family consists of ten public data streams kept in their natural temporal order. In both families the first 20\% of the retained rows form the training set and the remaining 80\% form the prediction stream, so that all methods observe exactly the same initial history and the same future rows in the same order.

\subsection{Synthetic Environments}
\label{app:synthetic_environments}

Table~\ref{tab:app-synthetic} lists the ten synthetic environments. Each environment is defined by a calibration source, a frozen drift specification with exactly three chronological drift events (one sudden, one gradual, one incremental), and a disjoint frozen test seed. The drift events may perturb feature marginals, feature correlations, the feature--label relation, and the class prior, with strengths drawn from the admissible band $[0.4,1.5]$. This band is wide enough to produce recoverable drift while excluding saturated or impossible streams.

\begin{table*}[t]
\centering
\caption{Synthetic evaluation environments (RCDS). Counts are the number of
materialised rows in the frozen CSV splits; feature counts are input
dimensions after preprocessing.}
\label{tab:app-synthetic}
\small
\setlength{\tabcolsep}{7pt}
\begin{tabular}{@{}lllrrrr@{}}
\toprule
Env. & Calibration source & Origin & Train & Stream & Feat. & Cls. \\
\midrule
eval1  & \code{digits}           & scikit-learn built-in (UCI-derived)      & 600  & 2400 & 64 & 10 \\
eval2  & \code{digits}           & scikit-learn built-in (UCI-derived)      & 640  & 2560 & 64 & 10 \\
eval3  & \code{iris}             & scikit-learn built-in (UCI)              & 600  & 2400 & 4  & 3  \\
eval4  & \code{bananas\_2400}    & River built-in (UCI Banana)              & 520  & 2080 & 2  & 2  \\
eval5  & \code{breast\_cancer}   & scikit-learn built-in (UCI WDBC)         & 600  & 2400 & 30 & 2  \\
eval6  & \code{vowel}            & OpenML CC18, ID 307 (UCI vowel)          & 600  & 2400 & 27 & 11 \\
eval7  & \code{vehicle}          & OpenML CC18, ID 54 (Statlog vehicle)     & 600  & 2400 & 18 & 4  \\
eval8  & \code{image\_segments}  & River built-in (UCI image segmentation)  & 600  & 2400 & 18 & 7  \\
eval9  & \code{eucalyptus}       & OpenML CC18, ID 188                      & 600  & 2400 & 48 & 5  \\
eval10 & \code{wine\_quality\_red} & UCI Wine Quality (red), $y=\mathbb{1}[q\ge 6]$ & 560 & 2240 & 11 & 2 \\
\bottomrule
\end{tabular}
\end{table*}

Row counts differ from the nominal stream length because rows are assigned to fixed blocks of equal size and the last partial block is dropped.

\subsection{Real Environments}
\label{app:real_environments}

Table~\ref{tab:app-real} lists the ten real streams used in our evaluation. No shuffling, subsampling, or random permutation is applied: the original source order is preserved. The first 20\% of the retained rows form the training set and the remaining
80\% form the prediction stream, so that all methods observe exactly the same initial history and the same future rows in the same order. Large streams are capped at 50{,}000 retained rows for tractability before the split.

\begin{table*}[t]
  \centering
  \caption{Real evaluation environments. ``Train'' and ``Stream'' are retained
  rows after preprocessing; ``Feat.'' is the input dimensionality after
  one-hot encoding (not the number of raw columns).}
  \label{tab:app-real}
  \footnotesize
  \setlength{\tabcolsep}{6pt}
  \begin{tabular}{@{}lllrrrr@{}}
  \toprule
  Environment & Source & Domain & Train & Stream & Feat. & Cls. \\
  \midrule
  airlines          & OpenML 42493 & aviation / flight delay        & 5393  & 21576 & 509 & 2  \\
  connect4          & OpenML 40668 & board game                     & 10000 & 40000 & 42  & 3  \\
  covertype         & OpenML 1596  & forestry / land cover          & 10000 & 40000 & 54  & 7  \\
  covpokelec        & OpenML 149   & multi-domain (forestry / poker / electricity) & 10000 & 40000 & 72 & 7 \\
  elec2             & OpenML 151   & electricity market             & 9062  & 36250 & 8   & 2  \\
  gesture           & OpenML 4538  & gesture / human activity       & 1974  & 7899  & 32  & 5  \\
  ozone             & OpenML 1487  & air quality / ozone level      & 506   & 2028  & 72  & 2  \\
  phishing          & OpenML 4534  & cybersecurity / phishing       & 2211  & 8844  & 30  & 2  \\
  spam              & OpenML 44    & email / spam detection         & 920   & 3681  & 57  & 2  \\
  weather\_nebraska & GitHub (scikit-multiflow) & weather / meteorology & 3631 & 14528 & 8 & 2 \\
  \bottomrule
  \end{tabular}
  \end{table*}

\subsection{MOA Environments Used in Ablation Study}
\label{app:moa_environments_ablation}

To evaluate the Skill-Only ablation under strictly controlled conditions, we construct 20 fixed MOA environments, partitioned evenly into \textit{Hold-in} and \textit{Hold-out} sets. All environments share an identical generator configuration and differ solely in their random seeds. Specifically, each environment is generated using the Hyperplane generator (\(d=10\) features, including two drifting features, and \(C=2\) classes) with \(5\%\) native label noise, and consists of 600 training rows followed by a 2,400-row evaluation stream. A single sudden drift occurs at the stream-local index of 1,200 (global index 1,800), with a transition width of 20 samples, splitting the evaluation stream into two equal segments of 1,200 rows. To ensure diversity, the base seed \(s\) (which initializes the pre-drift data) for the \textit{Hold-in} environments ranges from \texttt{20261205} to \texttt{20262105} with a step size of 100, while for the \textit{Hold-out} environments, \(s\) ranges from \texttt{20311205} to \texttt{20312105} with the same step size. For each environment, the post-drift concept is generated using the seed \(s+17\), and the \texttt{ConceptDriftStream} RNG seed is set to \(s+777\).

\subsection{MOA Environments Used in Robustness Analysis}
\label{app:moa_environments_robustness}

Table~\ref{tab:moa_config} details the configuration of the 20 synthetic MOA streams used in our robustness analysis, categorized into four drift severity levels (None, Mild, Moderate, and Severe). Each level consists of three Hyperplane streams and two RandomRBF streams. In the table, \(d\) and \(C\) denote the numbers of features and classes, \(K\) indicates the number of drift points, and \(\alpha\) represents the mixing weight of the new generator after each drift. Each dataset includes an 8,000-sample evaluation stream and a separate 1,000-sample training set, with 5\% random label flips injected into all streams.

\begin{table*}[t]
    \centering
    \caption{Configuration of the 20 synthetic MOA streams in the four-level drift ladder.}
    \label{tab:moa_config}
    \footnotesize
    \setlength{\tabcolsep}{6pt}
    \renewcommand{\arraystretch}{0.94}
    \resizebox{\textwidth}{!}{%
    \begin{tabular}{llccccclll}
      \toprule
      Level & Stream & Generator & \(d\) & \(C\) & \(K\) & \(\alpha\)
      & Drift positions & Segment lengths & Seed \(s\) \\
      \midrule
      \multirow{5}{*}{None}
        & hp-s0  & Hyperplane & 10 & 2 & \multirow{5}{*}{0} & \multirow{5}{*}{0.0}
        & \multirow{5}{*}{--} & \multirow{5}{*}{8000} & 900 \\
        & hp-s1  & Hyperplane & 10 & 2 & & & & & 917 \\
        & hp-s2  & Hyperplane & 10 & 2 & & & & & 934 \\
        & rbf-s0 & RandomRBF  & 10 & 3 & & & & & 900 \\
        & rbf-s1 & RandomRBF  & 10 & 3 & & & & & 917 \\
      \midrule
      \multirow{5}{*}{Mild}
        & hp-s0  & Hyperplane & 10 & 2 & \multirow{5}{*}{2} & \multirow{5}{*}{0.3}
        & \multirow{5}{*}{2667, 5333} & \multirow{5}{*}{2667, 2666} & 900 \\
        & hp-s1  & Hyperplane & 10 & 2 & & & & & 917 \\
        & hp-s2  & Hyperplane & 10 & 2 & & & & & 934 \\
        & rbf-s0 & RandomRBF  & 10 & 3 & & & & & 900 \\
        & rbf-s1 & RandomRBF  & 10 & 3 & & & & & 917 \\
      \midrule
      \multirow{5}{*}{Moderate}
        & hp-s0  & Hyperplane & 10 & 2 & \multirow{5}{*}{4} & \multirow{5}{*}{0.6}
        & \multirow{5}{*}{1600, 3200, 4800, 6400}
        & \multirow{5}{*}{1600} & 900 \\
        & hp-s1  & Hyperplane & 10 & 2 & & & & & 917 \\
        & hp-s2  & Hyperplane & 10 & 2 & & & & & 934 \\
        & rbf-s0 & RandomRBF  & 10 & 3 & & & & & 900 \\
        & rbf-s1 & RandomRBF  & 10 & 3 & & & & & 917 \\
      \midrule
      \multirow{5}{*}{Severe}
        & hp-s0  & Hyperplane & 10 & 2 & \multirow{5}{*}{6} & \multirow{5}{*}{0.9}
        & \multirow{5}{*}{1143, 2286, 3429, 4571, 5714, 6857}
        & \multirow{5}{*}{1143, 1142} & 900 \\
        & hp-s1  & Hyperplane & 10 & 2 & & & & & 917 \\
        & hp-s2  & Hyperplane & 10 & 2 & & & & & 934 \\
        & rbf-s0 & RandomRBF  & 10 & 3 & & & & & 900 \\
        & rbf-s1 & RandomRBF  & 10 & 3 & & & & & 917 \\
      \bottomrule
    \end{tabular}%
    }
\end{table*}

\section{Feature Observation}
\label{app:features_observation}

The adapter maintains groups of features, all statistics are computed by the same
deterministic routine, so the training reference and the stream blocks are
directly comparable.

\subsection{Training Observation}
\label{app:training_observation}

For the training split $\mathcal{D}_{\mathrm{train}}$ the
harness stores the fields listed in Table~\ref{tab:features-training}. These
fields cover the empirical class prior, row and missingness summaries, the
longest missing run per feature, per-feature mean and standard deviation over
numeric columns, and the structural descriptors computed on $D_{\mathrm{tr}}$, which
serve as the reference for the reference-relative features. The classifier
type and the preprocessing description are stored alongside these statistics.

\begin{table*}[t]
\centering
\caption{Training-observation fields stored by the harness for the training
split $\mathcal{D}_{\mathrm{train}})$.}
\label{tab:features-training}
\small
\setlength{\tabcolsep}{6pt}
\begin{tabular}{@{}p{0.24\linewidth}p{0.66\linewidth}@{}}
\toprule
Field & Definition \\
\midrule
\code{class\_ratio} & Empirical class prior $\pi_c=|\{i:y_i=c\}|/|\mathcal{D}_{\mathrm{train}}|$ \\
\code{rows} & Number of training rows \\
\code{missing\_ratio} & Fraction of missing cells \\
\code{zero\_ratio} & Fraction of zero cells after imputing missing values by zero \\
\code{longest\_missing\_block} & Per feature, length of the longest consecutive run of missing values \\
\code{feature\_mean} & Per-feature mean over numeric columns (missing values linearly interpolated) \\
\code{feature\_std} & Per-feature standard deviation (zero std.\ replaced by one) \\
\bottomrule
\end{tabular}
\end{table*}

\subsection{Stream Observation}
\label{app:stream_observation}

\textbf{Action-Slice Statistics.}
Let $X_t$ denote the action slice, i.e., the rows revealed by the most recent
action, with $n=|X_t|$ and feature $x_j=(x_{j,1},\dots,x_{j,n})$. For each
numeric feature, we compute four trend and shift statistics:
\begin{align*}
\text{global trend} &= \max_j \frac{|\hat\beta_j|\,n}{\sigma_j}, \\
\text{recent trend} &= \max_j \frac{|\hat\beta_j^{\mathrm{late}}|\,n/2}{\sigma_j}, \\
\text{level shift} &= \max_j \frac{|\bar x_j^{\mathrm{late}}-\bar x_j^{\mathrm{early}}|}{\sigma_j}, \\
\text{scale change} &= \max_j \frac{|\sigma_j^{\mathrm{late}}-\sigma_j^{\mathrm{early}}|}{\sigma_j},
\end{align*}
where $\hat\beta_j$ is the ordinary least-squares slope of $x_j$ on time,
``late'' denotes the second half of the slice, and $\sigma_j$ is the slice
standard deviation. In addition, we compute the remaining descriptors in
Table~\ref{tab:features-block}, including two reference-relative features:
covariate relation stability and recent event rate change.

\begin{table*}[t]
\centering
\caption{Action-slice statistics computed on the action slice $X_t$
($n=|X_t|$). The trend and shift statistics are defined in the text; the last
two rows are reference-relative.}
\label{tab:features-block}
\small
\setlength{\tabcolsep}{6pt}
\begin{tabular}{@{}p{0.3\linewidth}p{0.6\linewidth}@{}}
\toprule
Field & Definition \\
\midrule
\code{change\_strength} & Max.\ deviation from the trailing $\lfloor n/4\rfloor$-point rolling mean, normalised by $\sigma_j$ \\
\code{linear\_fit\_error\_ratio} & Mean over features of $\mathbb{E}[(x_{j,t}-x_{j,t-1})^2]/\operatorname{Var}(x_j)$ \\
\code{turning\_behaviour\_ratio} & Fraction of sign changes in first differences, averaged over features \\
\code{direction\_entropy} & Binary entropy of the first-difference sign distribution \\
\code{spectral\_concentration} & Max.\ normalised power of the centred DFT \\
\code{stability} & Variance of the means of four equal segments, averaged over features \\
\code{strongest\_covariate\_relation} & Largest absolute off-diagonal Pearson correlation \\
\code{covariate\_relation\_stability} & $\bigl|r_t^{\max}-r_{\mathrm{tr}}^{\max}\bigr|$ \\
\code{recent\_event\_rate\_change} & $\bigl|\text{zero\_ratio}_t-\text{zero\_ratio}_{\mathrm{tr}}\bigr|$ \\
\bottomrule
\end{tabular}
\end{table*}

\textbf{Monitoring Signals.}
Signals are computed on the consumed action slice using the chosen predictions
$\hat y$ and the revealed labels $y$. Table~\ref{tab:features-error} lists the
per-slice signals, covering the error rate, its within-slice change and
two-proportion test, class drift strength, feature shift strength, and the
ADWIN alarm. It also lists cumulative error windows over the revealed prefix:
the mean error over the last 100 rows, over the preceding 100 rows, their
difference, and the mean error over the last 200 rows. These fields remain
\code{null} until enough history exists, preventing the adapter from
conditioning on undefined statistics.

\begin{table*}[t]
\centering
\caption{Error and drift signals computed on the consumed action slice, using
the chosen predictions $\hat y$ and the revealed labels $y$. The last four rows
are cumulative windows over the revealed prefix.}
\label{tab:features-error}
\small
\setlength{\tabcolsep}{6pt}
\begin{tabular}{@{}p{0.24\linewidth}p{0.66\linewidth}@{}}
\toprule
Field & Definition \\
\midrule
\code{error\_rate} & $\frac{1}{n}\sum_i \mathbb{1}[y_i\ne\hat y_i]$ \\
\code{error\_rate\_change} & Difference between the error rate on the last $\min(100,n)$ rows and on the preceding rows of the same slice \\
\code{error\_rate\_test} & Two-proportion $z$ statistic comparing those two segments, with two-sided $p=2\Phi(-|z|)$ \\
\code{class\_drift\_strength} & Total-variation distance $\frac12\sum_c|\hat\pi_c-\pi_c|$ between the slice label distribution and the training prior, with the associated chi-square $p$-value against expected counts $n\pi_c$ \\
\code{feature\_shift\_strength} & $\max_j |\bar x_{t,j}-\mu_{\mathrm{tr},j}|/\sigma_{\mathrm{tr},j}$, the largest standardised mean shift relative to training \\
\code{adwin\_alarm} & Whether ADWIN ($\delta=0.002$) raised a drift alarm on the per-row error indicator during the slice; the detector is reset after an alarm \\
\code{error\_rate\_last\_100} & Mean error over the last 100 revealed rows \\
\code{error\_rate\_prev\_100} & Mean error over the preceding 100 rows \\
\code{error\_rate\_delta\_100} & Difference between the two preceding fields \\
\code{error\_rate\_last\_200} & Mean error over the last 200 revealed rows \\
\bottomrule
\end{tabular}
\end{table*}

\textbf{Counterfactual and Decision Records.}
For every decision, the harness records the accuracy of the chosen action and
of the opposite action over the \emph{same} $N$ rows: if the chosen action is
\code{predict}, the opposite is a retrain on the last 200/500/1000 revealed
rows; if the chosen action is \code{retrain}, the opposite is the prediction of
the model active before the retrain. This counterfactual accuracy is written to
the trace for post-hoc diagnosis and Skill auditing, and is never included in a
pre-decision context, so it cannot leak future information into the online
decision.

The context also contains \code{seen}, \code{remaining}, and
\code{rows\_since\_retrain}, plus the last five decisions. Each history entry
records the decision index, the number of rows seen, the action, $N$, the
chosen accuracy, the counterfactual accuracy, the error rate over the last 100
rows, and whether an ADWIN alarm fired. This provides a short-term memory of
what the adapter just did and how well it worked, without exposing any
unrevealed data.

\section{Skill Definition}
\label{app:skill_definition}

A Skill is a JSON object whose fields are summarized in
Table~\ref{tab:skill_fields}. The trigger is a boolean expression over
pre-decision fields, built from comparison leaves and
\code{all}/\code{any}/\code{not} composites, with paths resolved against the
current context. The action is either a prediction or a retrain over the last
$K$ revealed rows:
\begin{lstlisting}
{"kind": "predict", "n": N}
{"kind": "retrain", "n": N, "window": {"mode": "last_k", "k": K}}
\end{lstlisting}

A complete Skill definition therefore has the form illustrated below.

\begin{lstlisting}
  {
    "id": "retrain_after_sustained_error",
    "name": "Retrain After Sustained Error",
    "description": "After at least 300 rows without retraining
    and a 100-row error above 0.20, retrain on the last 400 rows
    and then predict 100 rows.",
    "status": "active",
    "enforcement": "advisory",
    "scope": {},
    "trigger": {
      "all": [
        {"field": "signals.error_rate_last_100", "op": ">", "value": 0.20},
        {"field": "state.rows_since_retrain", "op": ">=", "value": 300}
      ]
    },
    "action": {
      "kind": "retrain",
      "n": 100,
      "window": {"mode": "last_k", "k": 400}
    }
  }
\end{lstlisting}

\begin{table*}[t]
    \centering
    \caption{Fields of a Skill JSON object.}
    \label{tab:skill_fields}
    \small
    \setlength{\tabcolsep}{6pt}
    \begin{tabular}{@{}p{0.22\linewidth}p{0.68\linewidth}@{}}
    \toprule
    Field & Content \\
    \midrule
    \code{id} & Unique identifier of the Skill (e.g., \code{retrain\_after\_sustained\_error}). \\
    \code{name} & Human-readable name of the Skill. \\
    \code{description} & Natural-language summary of the trigger and action. \\
    \code{status} & Lifecycle status of the Skill (e.g., \code{active}). \\
    \code{enforcement} & Enforcement mode: \code{required} or \code{advisory}. \\
    \code{scope} & Optional scope object restricting where the Skill applies (e.g., \code{\{\}}). \\
    \code{trigger} & Boolean expression over pre-decision fields, built from comparison leaves and \code{all}/\code{any}/\code{not} composites, with paths resolved against the current context. \\
    \code{action} & Either \code{predict} with $N$, or \code{retrain} with $N$ and a \code{last\_k} window $K$. \\
    \bottomrule
    \end{tabular}
\end{table*}

\section{Evolution Rounds Performance}
\label{app:evolution_rounds}

This section reports the detailed performance of CoEMA across self-evolution rounds. Table~\ref{tab:self-evolution-round-details} presents the results from \(round_{0}\) to \(round_{10}\) on all 10 synthetic and 10 real test sets, where \(round_{0}\) denotes the initial policy before self-evolution. The last row reports the absolute improvement in percentage points (\(\Delta\), pp) from \(round_{0}\) to the final round. As shown, self-evolution consistently improves performance on most test sets, with particularly notable gains on several real test sets (e.g., +9.80 pp on spam and +4.70 pp on covp.), while performance on most synthetic test sets improves steadily and then stabilizes after a few rounds. These results indicate that the proposed self-evolution mechanism can effectively refine the policy over rounds and yield stable, cumulative performance gains.

\begin{table*}[htbp]
    \centering
    \caption{Detailed performance across CoEMA self-evolution rounds.}
    \label{tab:self-evolution-round-details}

    \definecolor{groupheader}{RGB}{226,224,235}
    \definecolor{rowgray}{RGB}{247,247,247}

    \scriptsize
    \setlength{\tabcolsep}{2pt}
    \renewcommand{\arraystretch}{0.95}
    \rowcolors{2}{rowgray}{white}

    \resizebox{\textwidth}{!}{
    \begin{tabular}{l *{20}{c}}
    \toprule
    \rowcolor{white}
    \multirow{2}{*}{Round}
    & \multicolumn{10}{c}{\cellcolor{groupheader}\textbf{Synthetic Test Sets}}
    & \multicolumn{10}{c}{\cellcolor{groupheader}\textbf{Real Test Sets}} \\
    \cmidrule(lr){2-11}\cmidrule(lr){12-21}
    \rowcolor{white}
    & eval1 & eval2 & eval3 & eval4 & eval5 & eval6 & eval7 & eval8 & eval9 & eval10
    & airl. & conn. & cove. & covp. & elec. & gest. & ozon. & phis. & spam & weat. \\
    \midrule
    \(round_{0}\)
    & 0.819 & 0.837 & 0.934 & 0.583 & 0.832 & 0.775 & 0.834 & 0.712 & 0.878 & 0.797
    & 0.624 & 0.730 & 0.881 & 0.866 & 0.783 & 0.387 & 0.935 & 0.945 & 0.865 & 0.755 \\
    \(round_{1}\)
    & 0.838 & 0.865 & 0.941 & 0.593 & 0.839 & 0.807 & 0.856 & 0.738 & 0.889 & 0.807
    & 0.621 & 0.738 & 0.909 & 0.904 & 0.772 & 0.416 & 0.940 & 0.945 & 0.922 & 0.777 \\
    \(round_{2}\)
    & 0.825 & 0.865 & 0.943 & 0.598 & 0.848 & 0.819 & 0.859 & 0.738 & 0.886 & 0.805
    & 0.619 & 0.741 & 0.913 & 0.911 & 0.778 & 0.407 & 0.940 & 0.950 & 0.941 & 0.771 \\
    \(round_{3}\)
    & 0.838 & 0.866 & 0.938 & 0.594 & 0.843 & 0.800 & 0.865 & 0.742 & 0.881 & 0.805
    & 0.624 & 0.740 & 0.913 & 0.911 & 0.781 & 0.419 & 0.940 & 0.946 & 0.954 & 0.775 \\
    \(round_{4}\)
    & 0.844 & 0.863 & 0.946 & 0.603 & 0.843 & 0.805 & 0.866 & 0.736 & 0.884 & 0.807
    & 0.621 & 0.738 & 0.913 & 0.912 & 0.772 & 0.414 & 0.943 & 0.947 & 0.963 & 0.774 \\
    \(round_{5}\)
    & 0.845 & 0.877 & 0.931 & 0.605 & 0.842 & 0.820 & 0.871 & 0.741 & 0.881 & 0.805
    & 0.621 & 0.740 & 0.913 & 0.912 & 0.772 & 0.427 & 0.941 & 0.946 & 0.865 & 0.775 \\
    \(round_{6}\)
    & 0.844 & 0.874 & 0.928 & 0.598 & 0.851 & 0.820 & 0.872 & 0.738 & 0.881 & 0.807
    & 0.621 & 0.741 & 0.913 & 0.912 & 0.776 & 0.418 & 0.941 & 0.944 & 0.954 & 0.775 \\
    \(round_{7}\)
    & 0.840 & 0.870 & 0.951 & 0.599 & 0.846 & 0.818 & 0.866 & 0.740 & 0.896 & 0.798
    & 0.624 & 0.741 & 0.913 & 0.913 & 0.785 & 0.421 & 0.942 & 0.952 & 0.902 & 0.774 \\
    \(round_{8}\)
    & 0.840 & 0.870 & 0.945 & 0.598 & 0.841 & 0.818 & 0.870 & 0.746 & 0.890 & 0.805
    & 0.624 & 0.741 & 0.913 & 0.913 & 0.785 & 0.421 & 0.942 & 0.953 & 0.941 & 0.775 \\
    \(round_{9}\)
    & 0.842 & 0.870 & 0.951 & 0.598 & 0.841 & 0.818 & 0.870 & 0.740 & 0.892 & 0.805
    & 0.624 & 0.741 & 0.913 & 0.913 & 0.785 & 0.421 & 0.942 & 0.954 & 0.963 & 0.773 \\
    \(round_{10}\)
    & 0.842 & 0.870 & 0.951 & 0.598 & 0.844 & 0.818 & 0.865 & 0.740 & 0.892 & 0.805
    & 0.624 & 0.741 & 0.913 & 0.913 & 0.784 & 0.421 & 0.942 & 0.954 & 0.963 & 0.775 \\
    \midrule
    \(\Delta\) (pp)
    & +2.30 & +3.30 & +1.70 & +1.50 & +1.20 & +4.30 & +3.10 & +2.80 & +1.40 & +0.80
    & +0.00 & +1.10 & +3.20 & +4.70 & +0.10 & +3.40 & +0.70 & +0.90 & +9.80 & +2.00 \\
    \bottomrule
    \end{tabular}
    }
\end{table*}

\bibliography{main}

\end{document}